\documentclass[namedreferences,hyperref,optionalrh]{spr-sola}
\usepackage{graphicx}        
\usepackage{color}           
\usepackage{breakurl}                         
\usepackage{amsmath}
\usepackage{booktabs}
\usepackage{multirow}
\usepackage{microtype}
\usepackage{amsfonts}
\usepackage{newtxtext,newtxmath} 
\usepackage{xcolor}
\usepackage{hyperref}

\chardef\us=`\_

\newcommand{\OCPLink}{\hyperref[subsec5_1]{OCP}}
\newcommand{\MSPLink}{\hyperref[subsec5_2]{MSP}}
\newcommand{\SPCLink}{\hyperref[subsec5_3]{SPC}}
\newcommand{\CLBULink}{\hyperref[subsec5_4]{CLBU}}

\begin{document}

\begin{frontmatter}
\title{Solar Radio Burst Detection Based on Multi-Prototype Guided Semi-Supervised DETR}

\author[addressref={aff1},email={12024215127@stu.ynu.edu.cn}]{\inits{F.N.}\fnm{Qiao}~\snm{Cheng}}

\author[addressref=aff1,email={zhouhao@ynu.edu.cn}]{\inits{F.}\fnm{Hao}~\snm{Zhou}\orcid{0000-0002-3150-7029}}

\author[addressref=aff1,email={haowu\text{\_}sise@ynu.edu.cn}]{\inits{F.}\fnm{Hao}~\snm{Wu}\orcid{0000-0002-0721-9596}}

\author[addressref=aff2,email={dongliang@ynao.ac.cn}]{\inits{T.}\fnm{Liang}~\snm{Dong}\orcid{0000-0002-4749-623X}}

\author[addressref=aff1,corref,email={gwyuan@ynu.edu.cn}]{\inits{F.}\fnm{Guowu}~\snm{Yuan}\orcid{0000-0002-8449-6861}}
\address[id=aff1]{School of Information Science and Engineering,Yunnan University, Kunming 650504, Yunnan Province, China}
\address[id=aff2]{Yunnan Observatories, Chinese Academy of Sciences, Kunming 650216, Yunnan  Province, China}

\runningauthor{Qiao Cheng et al.}
\runningtitle{Solar Radio Burst Detection Based on Multi-Prototype Guided Semi-Supervised DETR}

\begin{abstract}
Real-time detection of solar radio bursts (SRBs) is essential for solar physics research and space weather warning. Labeling spectra from solar radio spectrometers requires domain expertise in astronomy, as burst events exhibit large scale variations, weak signatures, complex noise, and a long-tailed distribution. Current fully supervised models require extensive manual annotation. Semi-supervised models require only limited annotations and are more suitable for this application. But existing semi-supervised object detection (SSOD) frameworks for SRB detection still exhibit insufficient detection accuracy and unstable training.In this paper, we propose a multi-prototype-guided SSOD transformer for SRB detection (Multi-Prototype Guided Semi-Supervised Detection Transformer for Solar Radio Burst, MGSDETR4SRB).
It aims to reduce label dependence through multi-dimensional prototype-guided pseudo-label filtering, improving supervision for tail classes and low-quality samples.
We design structure-guided prototype consistency learning and uncertainty-based consistency learning, suppress noise propagation, and enhance the recognition accuracy of weak-signal bursts and multi-scale bursts.
The model exhibits stable training and achieves high-precision detection of Type II, Type III, Type III s, Type IV, and Type V bursts. 
Experimental results show that the $mAP_{50}$ of the proposed model reaches 87.9\%, and the recall increases from 83.3\% to 91.7\%. 
In particular, the detection performance is significantly improved for the tail class Type IV as well as for Type III and Type III s bursts, which are easily confused with noise.
The proposed method achieves high-precision SRB detection, providing a useful reference for other astronomical information processing tasks with limited annotated data. 
\end{abstract}


\end{frontmatter}

\section{Introduction}
\label{sec1}

Solar radio burst(SRB) is transient, highly intense enhancements of radio emission occurring within the solar atmosphere \citep{Pick2008}.
Intense SRB exert profound impacts on the near-Earth space environment \citep{Carrano2009}. 
This event interferes with global navigation satellite system signals \citep{Sato2019} and elevates geomagnetically induced current risks via geomagnetic disturbances \citep{Pirjola2002}.
It also increases spacecraft anomalies \citep{Iucci2005} and single-event upset risks \citep{Petersen2011}.
It is crucial to efficiently and accurately monitor intense solar activity, mitigating space weather risks in space-infrastructure-dependent modern society.

In the 1940s, solar radiospectrographs emerged \citep{Wild1950}, enabling high-resolution time-frequency analysis of SRB mechanisms.
Solar radio dynamic spectra observe continuous solar flux density variations across time-frequency grids \citep{Wild1963}.
This dynamic spectral observation transitions solar physics from single-frequency qualitative analysis to multidimensional time-frequency representations.

Solar radio frequency, tightly coupled with coronal electron density, exhibits a systematic variation.
Unlike single-frequency observations, dynamic spectra completely capture the trajectory and dynamics of radiation sources in the corona \citep{Bastian1998}.
High-energy radiation events present as bright signal structures with specific drift morphology in spectrograms \citep{Pick2008}.
Distinct morphologies typically correspond to diverse burst types, reflecting fundamental plasma physics mechanisms.
Hence, constructing standardized, high-quality dynamic spectrum datasets has become a vital foundational task in this field.

Researchers have acquired massive observational data, with the deployment of global ground-based radio station networks like e-CALLISTO \citep{Benz2005}.
Raw voltage signals are digitized and calibrated, then converted into standardized Flexible Image Transport System(FITS) files for cross-station sharing and analysis \citep{Thompson2006}.
Researchers systematically annotate the temporal bounds and frequency spans of bursts building on this, gradually forming structured databases \citep{Lobzin2009}.
This process heavily relies on expert visual inspection, incurs high costs alongside boundary inconsistencies, introduces systematic label noise, and severely hinders data-driven model development.

Earliest works on automated SRB detection primarily focused on asserting burst existence, lacking fine-grained time-frequency localization \citep{Ma2017}.
Recently, research has shifted toward object detection.
It establishes spatial references for physical inversion via SRB boundary localization in the time-frequency domain \citep{Majee2024}.
However, frequency-domain overlap, ambiguous features, and complex background noise persist, constraining model performance in multi-target and weak-signal localization.
Existing detection methods are primarily based on fully supervised learning.
Fully supervised methods face limited generalization and scalability under scarce and noisy labels in real-world scenarios \citep{Scully2023}.
In contrast, systematic studies on semi-supervised and unsupervised learning for SRB detection remain extremely scarce, lacking a task-oriented complete framework \citep{Li2022}.
Developing semi-supervised object detection(SSOD) methods for SRB is of significant scientific and practical importance against this backdrop.

\section{Related Works}
\label{sec2}
\subsection{Solar Radio Burst object detection}
\label{subsec2_1}

SRB detection has evolved from traditional image processing and classical machine learning, to modern deep learning.
Its core focus has shifted from mere signal existence judgment, to fine-grained classification, target detection of burst regions, and parameter inversion.

In early studies, scholars primarily relied on manually designed statistical features to identify outbreaks.
Lobzin et al.(2009) proposed a statistical detection method based on the autocorrelation function to eliminate background noise by analyzing variations in flux thresholds within dynamic spectra  \citep{Lobzin2009}.
Chen et al.(2016) applied deep representation learning to classify SBRS spectrograms and improve multi-class recognition  \citep{Chen2016}.
Zhang et al.(2018) developed a Hough-transform-based system for automatic Type III detection and drift-rate estimation  \citep{Zhang2018}.
However, due to the highly time-varying and non-stationary nature of solar radio background noise, traditional fixed-threshold methods struggle to adapt to complex environments.

Early deep-learning studies on SRB mainly addressed classification.
Ma et al.(2017) introduced multimodal deep learning for SRB classification and established an early benchmark \citep{Ma2017}.
Guo et al.(2022) improved classification by combining convolutional and memory units for spectral and temporal features \citep{Guo2022}.
Research then shifted from classification to detection.
Scully et al.(2021) marked this transition with YOLOv2-based Type III burst localization \citep{Scully2021}.
Scully et al.(2023) further improved detection using congruent models and simulated data for robust Type III localization \citep{Scully2023}.
Zhang et al.(2024) extended detection to multiple burst categories and refined boundary extraction in dynamic spectra \citep{Zhang2024}.
Deng et al.(2024) advanced real-time multi-category detection and improved practical deployment for operational monitoring \citep{Deng2024}.
Majee et al.(2024) showed precise boundary localization can support subsequent physical inversion in dynamic spectra \citep{Majee2024}.
Wang et al.(2025) further improved SRB detection using Deformable DETR and achieved robust multi-category localization under complex noise \citep{Wang2025}.
Jiang et al.(2026) introduced few-shot object detection to address label scarcity in Type III burst identification \citep{Jiang2026}.

The aforementioned studies still face four major limitations despite their significant progress.
(1) Traditional supervised deep learning methods depend on large-scale labeled datasets, with expert annotation being costly and labor-intensive.
(2) The data exhibits a long-tailed distribution; identifying rare burst types is difficult, and detection accuracy is insufficient.
(3) Boundary localization remains unstable under strong noise and complex multi-scale burst structures.
Semi-supervised and unsupervised SRB detection still lacks a unified and systematic framework.


\subsection{Semi-supervised object detection}
\label{subsec2_2}

SSOD leverages limited labeled data and abundant unlabeled data to train detectors.
It generates pseudo-labels via a teacher-student framework and optimizes the student through consistency regularization.
SSOD models have evolved from single-stage and two-stage architectures to the current end-to-end frameworks.

In single-stage detectors, Zhou et al. (2022) proposed Dense Teacher, a representative single-stage SSOD framework \citep{Zhou2022}.
It introduces region-level consistency and dense pseudo-label selection to improve stability and small-object recall.
Wang et al. (2023) proposed Consistent Teacher for single-stage SSOD \citep{Wang2023}.
Cross-view and cross-stage consistency reduce pseudo-label drift and suppress accumulated noise.

In two-stage detectors, Sohn et al. (2020) introduced STAC, a foundational two-stage SSOD framework \citep{Sohn2020}.
It generates pseudo-labels on weak views and trains students with strong augmentations.
Liu et al. (2021) proposed Unbiased Teacher with EMA teacher updates and class-balance correction \citep{Liu2021}.
It improves unlabeled data utilization, but detection remains constrained by pseudo-label quality.
Xu et al. (2021) proposed Soft Teacher, an end-to-end two-stage SSOD framework \citep{Xu2021}.
Soft classification scores and box jittering improve supervision for hard instances and long-tailed categories.

In end-to-end detectors, Wang et al. (2022) proposed Omni-DETR, extending SSOD to transformer-based end-to-end detection \citep{Wang2022}.
It unifies multi-source weak supervision and filters pseudo-labels through bipartite matching.
Zhang et al. (2023) proposed Semi-DETR, the first end-to-end transformer framework for SSOD \citep{Zhang2023}.
Set-based optimization unifies classification and localization, but query initialization and convergence remain challenging.
Shehzadi et al. (2024) proposed Sparse Semi-DETR with query refinement and reliable pseudo-label filtering \citep{Shehzadi2024}.
It improves small-object and occlusion detection by refining queries and removing low-quality pseudo-boxes.
Shehzadi et al. (2025) further proposed STEP-DETR for DETR-based SSOD \citep{Shehzadi2025}.
Super Teacher and text-guided queries improve pseudo-label quality, confidence calibration, and training stability.

Overall, existing SSOD methods applied to SRB detection still exhibit shortcomings in four aspects:
(1) Most methods still rely solely on the teacher model's confidence to filter pseudo-labels.
(2) False positives are easily introduced, with noise propagation amplified under complex noise, weak signals, and faint bursts.
(3) The two-stage framework remains susceptible to class imbalance and long-tail distributions in SRB detection.
(4) It converges slowly and exhibits unstable localization under complex SRB backgrounds and multi-scale targets.

\section{Contribution}
\label{sec3}

To alleviate the aforementioned limitations,we propose a self-training detection framework for SRB based on Semi-DETR, MGSDETR4SRB(Multi-Prototype Guided Semi-Supervised Detection Transformer for Solar Radio Burst).
Semi-DETR retains the advantages of an anchor-free, end-to-end approach.
Its staged hybrid matching strategy overcomes inefficient pseudo-label matching and uncertain query assignment in conventional DETR \citep{Carion2020}.
This mechanism alleviates long-tailed distributions by increasing tail-class positives, thereby improving detection performance.
It also improves weak-burst recognition through cross-view query consistency by aligning semantic features across views.

In this paper,our proposed MGSDETR4SRB framework incorporates three core innovative mechanisms based on the advantages of Semi-DETR.
We propose a multi-modal prototype-guided pseudo-label filtering (\MSPLink) mechanism based on probabilistic consistency.
\MSPLink constructs an offline multi-dimensional feature prototype library (\OCPLink) by integrating semantic features (SF), Hue Feature Statistical Descriptor (HFSD), and Directional Structure (DS) features.
This multi-modal evaluation strategy improves pseudo-label quality and alleviates insufficient supervision for tail classes.

We further propose Structure-guided Prototype Consistency (\SPCLink) for aligning offline multi-dimensional feature prototypes with online representations. SPC performs soft prototype alignment using support-query learning and uncertainty-aware weighting.
It distinguishes reliable structural patterns from unstable noise, avoiding information loss caused by threshold-based filtering. \SPCLink preserves intra-class structural variations, prevents feature collapse, and improves discrimination of morphologically complex bursts.

Then, We introduce Consensus Learning based on Uncertainty (\CLBULink) to enhance reliable representation learning. \CLBULink jointly models classification and localization uncertainties to construct a unified risk score for sample reliability estimation.
It suppresses gradients from highly uncertain samples via exponential weighting while preserving reliable learning signals.
This adaptive weighting mitigates noise interference and enhances weak-burst detection with improved training stability.

The main contributions of this study are summarized as follows:

(1) We construct a robust self-training detection framework for SRB detection, MGSDETR4SRB.
It delivers reliable detection under strong noise, weak signals, scarce annotations, and long-tailed class distributions.

(2) We design Multi-dimensional Semantic Prototypes (\MSPLink) for probability-consistent pseudo-label selection.
It integrates semantic, color-statistical, and drift-structural cues using an Offline Class Prototype bank (\OCPLink).
This improves pseudo-label quality and strengthens supervision for tail classes.

(3) We propose Structure-guided Prototype Consistency (\SPCLink) for soft alignment between offline prototypes and online representations.
It mitigates feature collapse, improves query semantics, and enhances discrimination of morphologically complex bursts.

(4) We introduce Consensus Learning based on Uncertainty (\CLBULink) to stabilize supervision in noisy solar radio spectrograms.
It improves robust detection of weak bursts and long-tailed classes under scale variation and localization drift.
\section{SRB Data Set}
\label{sec4}

Constructing a high-reliability dataset is a prerequisite for conducting SSOD for SRB detection.
The raw observational data used in this study are derived from the FITS archives of the e-CALLISTO international solar radio observation network.
This global network achieves all-weather broadband monitoring through the continuous longitudinal distribution of its stations.
Its dynamic spectrum data is highly authoritative in terms of signal-to-noise ratio and temporal continuity \citep{Benz2009}.
We systematically extracted FITS files containing radio bursts recorded between 2021 and 2024,segmented them using fixed time windows.
High-dimensional observational data are mapped to pseudo-color spectrograms via dimensionality reduction using the specialized astronomical package pyCALLISTO \citep{Pawase2020}.
Then, We performed pixel-level bounding-box localization and category annotation for burst instances, constructing a COCO-format dataset based on official event logs.

In the classification system for SRB, the Type I bursts manifest as high-frequency, short-duration pulses superimposed on a stable or slowly drifting background radiation.
This study did not include it because its extreme physical properties make high-precision boundary localization within the conventional spectrum difficult to achieve.
Furthermore, typical Type III bursts are extremely short-lived.
It frequently exhibits dense, clustered structures consisting of 3 to 10 pulses and lasting up to 60 seconds in actual observations.
In this paper, clustered Type III events are independently defined as the "Type IIIs" class.

\begin{figure}[t]

\centering

\includegraphics[width=1.0\linewidth,height=0.75\textheight,keepaspectratio]{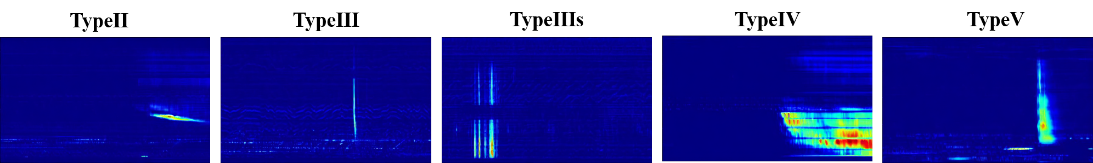}

\caption{Illustrations of the five types of SRBs (where Type IIIs represents Type III SRBs appearing in group form).}\label{fig1}

\end{figure}

\begin{table}[t]
\centering
\caption{SRB Spectrogram Dataset}
\label{tab1}
\footnotesize
\setlength{\tabcolsep}{4pt}
\renewcommand{\arraystretch}{1.1}
\begin{tabular}{@{}cccccccc@{}}
\toprule
Dataset & images & instances & II & III & IIIs & IV & V \\
\midrule
Training set (Labeled)   & 6200  & 7673 & 337 & 5732 & 1296 & 31 & 167 \\
Training set (Unlabeled) & 12000 & ---  & --- & ---  & ---  & --- & --- \\
Validation set           & 2621  & 3244 & 128 & 2481 & 562  & 30 & 69 \\
\bottomrule
\end{tabular}
\end{table}

We ultimately established a five-category detection system comprising Type II, Type III, Type IIIs, Type IV, and Type V, as shown in Figure \ref{fig1}.
Given that a single 15-minute window is often accompanied by multiple concurrent or alternating radiation events.
The total number of instances significantly exceeds the number of base images.
The final dataset comprises 8,821 high-quality annotated images and 12,000 unannotated images.
The labeled data were randomly split into independent training and validation sets at a 7:3 ratio.
The specific distribution of instances for each category is detailed in Table \ref{tab1}.

\section{Method}
\label{sec5}

\begin{figure}[t]

\centering

\includegraphics[width=1.0\linewidth,height=1.0\textheight,keepaspectratio]{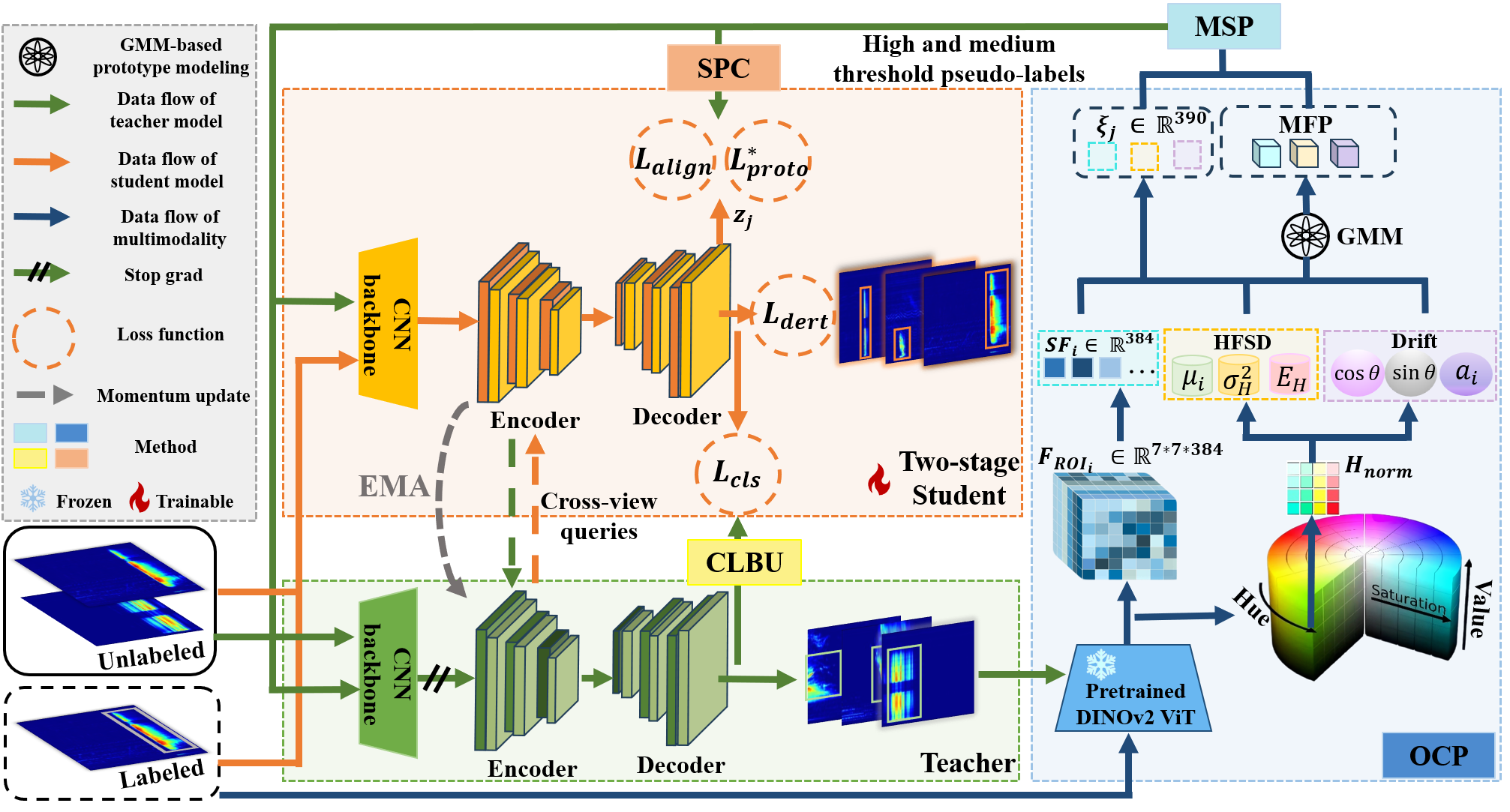}

\caption{The overall structure of MGSDETR4SRB.
The framework consists of an online training stage with student (orange) and teacher (green) networks, and an offline OCP construction stage (blue).
The online and offline stages are bridged by the MSP mechanism.
The online stage leverages SPC and CLBU modules to optimize training with structural and uncertainty-aware constraints.}\label{fig2}

\end{figure}

Existing SSOD methods are constrained by the inherently heavy annotation burden, severe class imbalance, and long-tailed distribution characteristic of SRB data.
Mainstream frameworks often exhibit slow convergence and unstable boundary localization when handling complex background noise, faint signals, and multi-scale targets.
Therefor,we construct an offline construction of multi-dimensional feature prototype(\OCPLink) and design multi-prototype guided pseudo-label filtering(\MSPLink).
Then,we integrate structure-guided prototype consistency(\SPCLink) and consensus learning mechanism based on uncertainty(\CLBULink) to improve Semi-DETR.
Developing a novel SRB detection framework named MGSDETR4SRB.
We illustrate the overall workflow of the method and the collaborative relationships between the various modules in Figure \ref{fig2}.

MGSDETR4SRB consists of two stages: \OCPLink\ and the online two-stage joint teacher-student training.
In the offline phase, we construct multi-dimensional vectors integrating features related to hue feature statistical descriptor and directional structures.
Then, model intra-class multimodal distributions via Gaussian Mixture Model(GMM) to establish prototype banks.
In the online stage, Semi-DETR is trained with labeled $D_l$ and unlabeled $D_u$ sets under 1\%, 5\%, and 10\% annotation ratios.
The first stage employs one-to-many matching for robust query initialization.
The second stage adopts one-to-one matching and introduces prototype consistency with uncertainty constraints to refine pseudo-labels and enhance robustness.

\subsection{Offline construction of multi-dimensional feature prototype (OCP)}
\label{subsec5_1}
SRB detection faces dual bottlenecks of rapidly growing input tensors and prohibitive computational costs.
We design an offline feature decoupling mechanism that pre-extracts and caches dataset features before training to overcome hardware limitations and incorporate deep semantic priors.
Architecturally, we adopt the lightweight vision foundation model DINOv2 with the ViT-S/14 backbone as the feature extractor.
DINOv2 exhibits no category-specific semantic bias and retains abstract feature extraction after radio-domain fine-tuning.

\begin{figure}[t]

\centering

\includegraphics[width=1.0\linewidth,height=1.0\textheight,keepaspectratio]{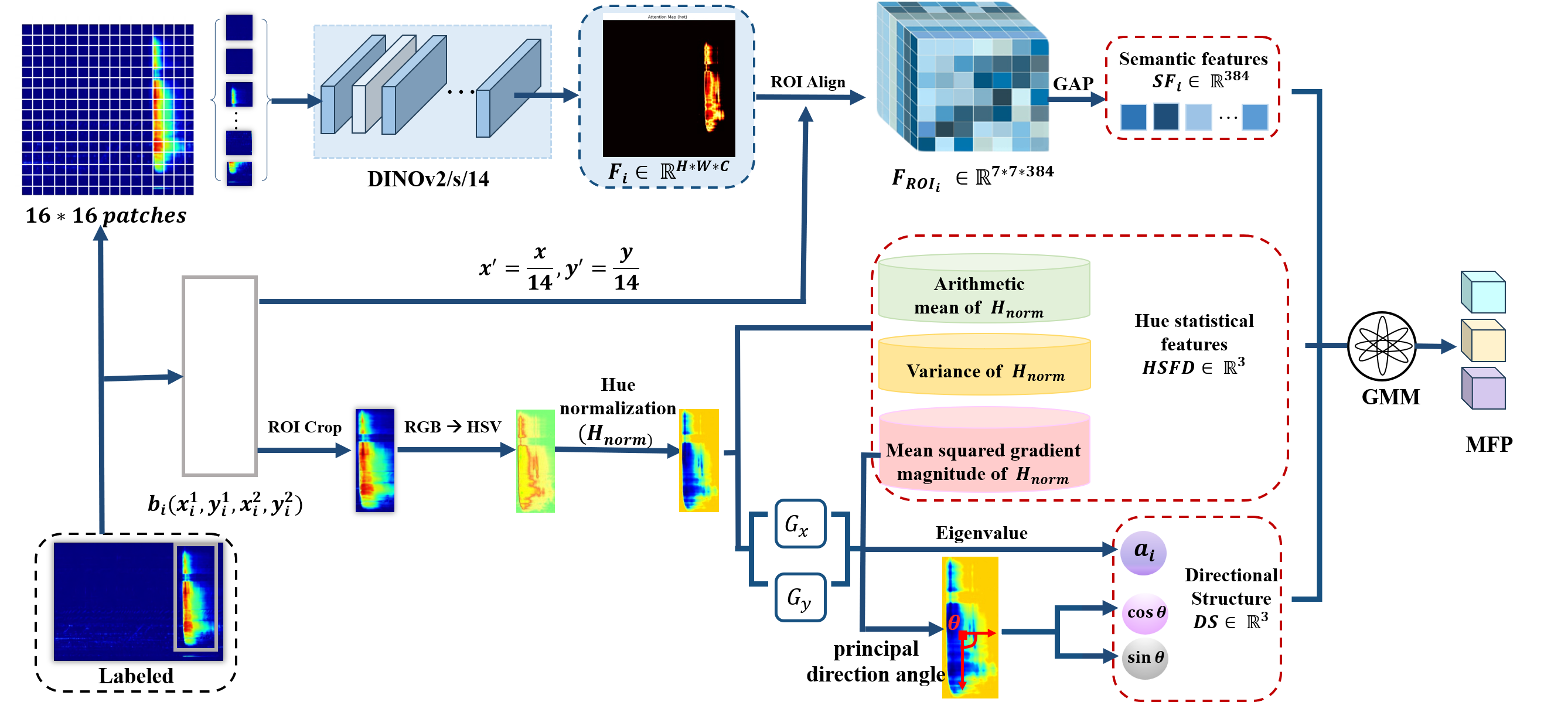}

\caption{Offline construction process of the MFP(OCP).
$b_i$ represents the target region, while $x$ and $y$ represent the horizontal and vertical coordinates.
$F_{\mathrm{ROI}_i}$ represents the feature tensor of the region of interest.
$G_x$ and $G_y$ represents the gradient components in the horizontal and vertical directions.
$a_i$ represents the anisotropy of the eigenvalues of the structure tensor matrix.
$\theta$ represents the principal orientation angle of the region of interest.}\label{fig3}
\end{figure}

The multi-dimensional vector is composed of semantic features(SF),hue feature statistical descriptor(HFSD), and directional structure(DS).
The construction process is illustrated in Figure \ref{fig3}.

SF exploits the strong semantic representation capacity of large-scale self-supervised models.
Specifically, the fine-tuned DINOv2 backbone extracts a feature map denoted by $F_i$.
\begin{equation}
F_i \in \mathbb{R}^{H \times W \times C},
\end{equation}
where $i$ indexes images, and $H$, $W$, and $C$ denote spatial resolutions and channel dimensionality.
This map encodes the global high-level semantics of the input spectrogram.
Let the $i$-th candidate box be
\begin{equation}
\mathbf{b}_i = (x_1, y_1, x_2, y_2).
\end{equation}

We apply ROI Align on $F_i$ to sample fixed-size local instance features.
The output size is set to $k \times k$, where $k=7$.
Thus, the regional feature tensor is
\begin{equation}
F_{\mathrm{ROI}_i} \in \mathbb{R}^{7 \times 7 \times 384}.
\end{equation}

To obtain a fixed-length instance semantic vector, we apply global average pooling to the ROI features.
Then, we perform dimension-wise z-score normalization to obtain standardized semantic feature representations:
\begin{equation}
\widetilde{SF}_i = \operatorname{GAP}\left(F_{\mathrm{ROI}_i}\right), \quad \widetilde{SF}_i \in \mathbb{R}^{384},
\end{equation}
\begin{equation}
SF_i = \operatorname{zscore}\left(\widetilde{SF}_i\right), \quad SF_i \in \mathbb{R}^{384}.
\end{equation}

HFSD characterizes statistical properties and local structural variations of target regions in spectral and color spaces.
It is composed of a chromaticity statistics vector comprising the chromaticity center, chromaticity variance, and structural energy.
Specifically, the ROI region of each bounding box $b_i$ is converted from RGB into HSV color space.
HSV space separates chromatic and intensity information, where the Hue (H) component represents color attributes.
Hue serves as a stable visual proxy for radiation intensity structures and guides feature modeling under the unified pseudo-color mapping.
First, the Hue channel is normalized to suppress inter-image range variations.
Let $p$ denote pixel positions within the ROI, and let $N$ denote the pixel count.
The normalized Hue map is defined as
\begin{equation}
H_{\mathrm{norm}}(p) \in [0,1].
\end{equation}

We then compute the Hue centroid to describe the average chromatic tendency.
It is defined as the arithmetic mean of normalized Hue values within the ROI.
\begin{equation}
\widetilde{\mu}_H = \frac{1}{N}\sum_{p=1}^{N} H_{\mathrm{norm}}(p).
\end{equation}

In astronomical spectrograms, specific physical structures often correspond to characteristic Hue distributions.
As a first-order statistic, the Hue mean captures the dominant chromatic attribute of the ROI.
However, first-order statistics cannot characterize intraregional heterogeneity.
We therefore introduce Hue variance to quantify dispersion, structural stability, and spatial consistency.
\begin{equation}
\widehat{\sigma_H^2} = \frac{1}{N}\sum_{p=1}^{N}\left(H_{\mathrm{norm}}(p)-\widetilde{\mu}_H\right)^2.
\end{equation}
\begin{equation}
\widetilde{\sigma_H^2} = \log\left(1+\widehat{\sigma_H^2}\right).
\end{equation}

Low $\widetilde{\sigma_H^2}$ indicates concentrated chromatic distributions with weak internal variation.
High $\widetilde{\sigma_H^2}$ indicates sharp chromatic transitions, complex textures, or mixed chromatic components.
To characterize spatial topology, we further introduce gradient-based structural analysis.
Unlike pixel statistics, gradients directly encode local spatial variation trends.
For each ROI, gradients are computed from the normalized Hue map.
To improve robustness, Sobel operators are applied after Gaussian smoothing.
The horizontal and vertical gradient components are obtained as
\begin{equation}
G_x = \frac{\partial H_{\mathrm{norm}}}{\partial x}, \quad G_y = \frac{\partial H_{\mathrm{norm}}}{\partial y}.
\end{equation}
where, $G_x$ and $G_y$ quantify Hue variation rates along the $x$ and $y$ directions.
The gradient vector $(G_x,G_y)$ describes local variation direction and magnitude.
We next define structural energy to quantify overall Hue variation strength.
It equals the mean squared gradient magnitude over the ROI.
\begin{equation}
\widehat{E}_H = \frac{1}{N}\sum_{p=1}^{N}\left(G_x^2+G_y^2\right)
= \frac{1}{N}\sum_{p \in \mathrm{ROI}_i}\left\|\nabla H_{\mathrm{norm}}(p)\right\|^2.
\end{equation}
\begin{equation}
\widetilde{E}_H = \log\left(1+\widehat{E}_H\right).
\end{equation}

Structural energy effectively captures burst boundaries and spatial extents.
High $\widetilde{E}_H$ indicates strong boundaries, complex textures, or abrupt chromatic transitions.
Low $\widetilde{E}_H$ indicates weak local contrasts and smooth chromatic distributions.
We finally apply dimension-wise z-score normalization to these three statistics.
\begin{equation}
\mu_H = \operatorname{zscore}\left(\widetilde{\mu}_H\right), \quad
\sigma_H^2 = \operatorname{zscore}\left(\widetilde{\sigma_H^2}\right), \quad
E_H = \operatorname{zscore}\left(\widetilde{E}_H\right).
\end{equation}
The final three-dimensional HFSD vector is defined as
\begin{equation}
\mathrm{HFSD}_i = \left(\mu_H,\sigma_H^2,E_H\right), \quad \mathrm{HFSD}_i \in \mathbb{R}^{3}.
\end{equation}

Using only the aforementioned features is insufficient to accurately characterize real burst events.
Statistical analysis reveals numerous noise and burst events with highly similar visual characteristics in the dataset.
However, noise events exhibit random instability, whereas bursts present consistent spatial structures within specific categories.
Accordingly, we model ROI gradient fields using structure tensor theory to extract dominant orientations and anisotropy.
Since single-pixel gradients cannot capture global structures, we aggregate regional gradients via statistical expectations to derive robust structural descriptors.
Specifically, second-order gradient statistics define the structure tensor components.
Parameters $A$ and $B$ quantify horizontal and vertical gradient energies.
Parameter $C$ measures the coupling between orthogonal gradient components.
\begin{equation}
A = \mathbb{E}\left(G_x^2\right), \quad B = \mathbb{E}\left(G_y^2\right), \quad C = \mathbb{E}\left(G_x G_y\right).
\end{equation}

The structure tensor is formulated as
\begin{equation}
J =
\begin{bmatrix}
A & C \\
C & B
\end{bmatrix}.
\end{equation}

This tensor robustly captures local directional distributions.
Determining the dominant orientation is central to structure analysis.
In textured or striped regions, gradients usually concentrate along a principal direction.
We therefore estimate the dominant orientation as
\begin{equation}
\theta = \frac{1}{2}\arctan\left(\frac{2C}{A-B}\right).
\end{equation}

Angular periodicity can invalidate direct distance measurements.
We therefore map $\theta$  into $\left(\cos\theta,\sin\theta\right)$ for continuous representation.
This mapping enables joint clustering with other feature modalities.
We next perform eigenvalue decomposition on the structure tensor $J$.
Let $\lambda_1$ and $\lambda_2$ denote its eigenvalues, where $\lambda_1 \geq \lambda_2$.
$\lambda_1$ represents gradient energy along the principal direction.
$\lambda_2$ represents gradient energy along the orthogonal direction.
Their relative difference reflects directional consistency within the ROI.
We further compute anisotropy $a$ to quantify directional concentration.
\begin{equation}
a = \frac{\lambda_1-\lambda_2}{\lambda_1+\lambda_2+\zeta}, \quad 0 \leq a \leq 1,
\end{equation}
where $\zeta$ is a numerical stabilization term.
Small $a$ indicates homogeneous textures or weak structural organization.
Large $a$ indicates pronounced directional gradients within the region.
We therefore obtain three directional descriptors for each ROI.
\begin{equation}
\mathrm{DS}_i = \left(\cos\theta,\sin\theta,a\right).
\end{equation}

We concatenate the information from the various dimensions mentioned above.
Each candidate target region can be represented as a multi-dimensional feature vector:
\begin{equation}
\xi_i = \left[\lambda_S SF_i,\lambda_H \mathrm{HFSD}_i,\lambda_D \mathrm{DS}_i\right].
\end{equation}
where, $\lambda_S$, $\lambda_H$, and $\lambda_D$ are the balancing weights for the different eigenvectors (details in Section \ref{subsubsec6_4_4}).
SRB are physically constrained by electron trajectories, magnetic topology, and radiation evolution, exhibiting substantial morphological diversity.
Such complex physical mechanisms prevent samples from converging toward a single center in feature space.
Therefore, we introduce GMM to characterize nonlinear multidimensional distributions in the feature space.
Next, we introduce prototype construction, parameter learning, and probabilistic discrimination in sequence.
Assume that each category $c$ contains $N_c$ instances.
The feature set of category $c$ is written as
\begin{equation}
X_c=\{\xi_1,\xi_2,\xi_3,\ldots,\xi_{N_c}\}, \quad \xi_i \in \mathbb{R}^{390}.
\end{equation}

Let $K$ denote the prototype number, with $K=7$ (details in Section \ref{subsubsec6_4_5}).
Let $d$ denote the feature dimensionality.
$\pi_k$, $m_k$, and $\Sigma_k$ denote the mixture weight, center vector, and covariance matrix.
These parameters are learned automatically by the offline EM algorithm.
GMM models class features as a weighted combination of $K$ Gaussian components.
Its formulation is given by
\begin{equation}
N(\xi|m_k,\Sigma_k)=\frac{1}{(2\pi)^{d/2}|\Sigma_k|^{1/2}}
\exp\left(-\frac{1}{2}(\xi-m_k)^T\Sigma_k^{-1}(\xi-m_k)\right).
\end{equation}
\begin{equation}
p(\xi|c)=\sum_{k=1}^{K}\pi_k N(\xi|m_k,\Sigma_k).
\end{equation}

Each Gaussian component represents one prototype pattern.
In SRB scenes, different prototypes correspond to different drift angles, chromatic structures, and texture anisotropies.
EM maximizes the observed-data log-likelihood by alternating E-steps and M-steps.
In the E-step, we compute the posterior probability $\gamma_{ik}$ for each prototype.
It measures the matching degree between each burst instance and one structural pattern.
In the M-step, $\pi_k$, $m_k$, and $\Sigma_k$ are updated using $\gamma_{ik}$.
High-dimensional small-sample settings destabilize covariance estimation.
We therefore employ a responsibility-weighted low-rank covariance model.
The update equations are
\begin{equation}
\gamma_{ik}=\frac{\pi_k N(\xi_i|m_k,\Sigma_k)}{\sum_{j=1}^{K}\pi_j N(\xi_i|m_j,\Sigma_j)}.
\end{equation}

\begin{equation}
\pi_k=\frac{1}{N_c}\sum_{i}^{N_c}\gamma_{ik}.
\end{equation}
\begin{equation}
m_k=\frac{\sum_{i}^{N_c}\gamma_{ik}\xi_i}{\sum_{i}^{N_c}\gamma_{ik}}.
\end{equation}

\begin{equation}
\Sigma_k'=\frac{\sum_{i}^{N_c}\gamma_{ik}(\xi_i-m_k)(\xi_i-m_k)^T}{\sum_{i}^{N_c}\gamma_{ik}}.
\end{equation}

We then decompose $\Sigma_k'$ and retain the first $r_k$ principal directions.
These directions define the low-rank subspace $U_k$.
The remaining eigenvalues estimate the isotropic noise term.
\begin{equation}
\Sigma_k'=V_k \, \mathrm{diag}(\nu_{(k,1)},\nu_{(k,2)},\ldots,\nu_{(k,d)}) V_k^T,
\quad \nu_{(k,1)}>\ldots>\nu_{(k,d)}\geq 0.
\end{equation}

\begin{equation}
U_k=[\upsilon_{(k,1)},\upsilon_{(k,2)},\ldots,\upsilon_{(k,r_k)}], \quad
r_k=\min(r_{\max},d).
\end{equation}

\begin{equation}
\varpi_k^2=\frac{1}{d-r_k}\sum_{j=r_k+1}^{d}\nu_{(k,j)}.
\end{equation}
\begin{equation}
\Lambda_k=\mathrm{diag}(\max(\nu_{(k,1)}-\varpi_k^2,\epsilon),\ldots,\max(\nu_{(k,r_k)}-\varpi_k^2,\epsilon)).
\end{equation}
where, $V_k$ contains orthonormal eigenvectors.
$\upsilon_{(k,j)}$ denotes the principal direction.
$\nu_{(k,j)}$ denotes the corresponding eigenvalue.
$d$ is the feature dimensionality.
$r_{\max}$ is the predefined maximum rank.
$\epsilon$ is a small positive constant.
The final low-rank covariance is
\begin{equation}
\Sigma_k=U_k \Lambda_k U_k^T+\varpi_k^2 I.
\end{equation}

EM repeats these updates until the log-likelihood converges.
We finally obtain the prototype set of category $c$ as
\begin{equation}
P_c=\{(\pi_1,m_1,\Sigma_1),(\pi_2,m_2,\Sigma_2),\ldots,(\pi_K,m_K,\Sigma_K)\}.
\end{equation}

\subsection{Multi-modal prototype-guided pseudo-label filtering(MSP)}
\label{subsec5_2}

\begin{figure}
\centering
\includegraphics[width=1.0\linewidth,height=1.0\textheight,keepaspectratio]{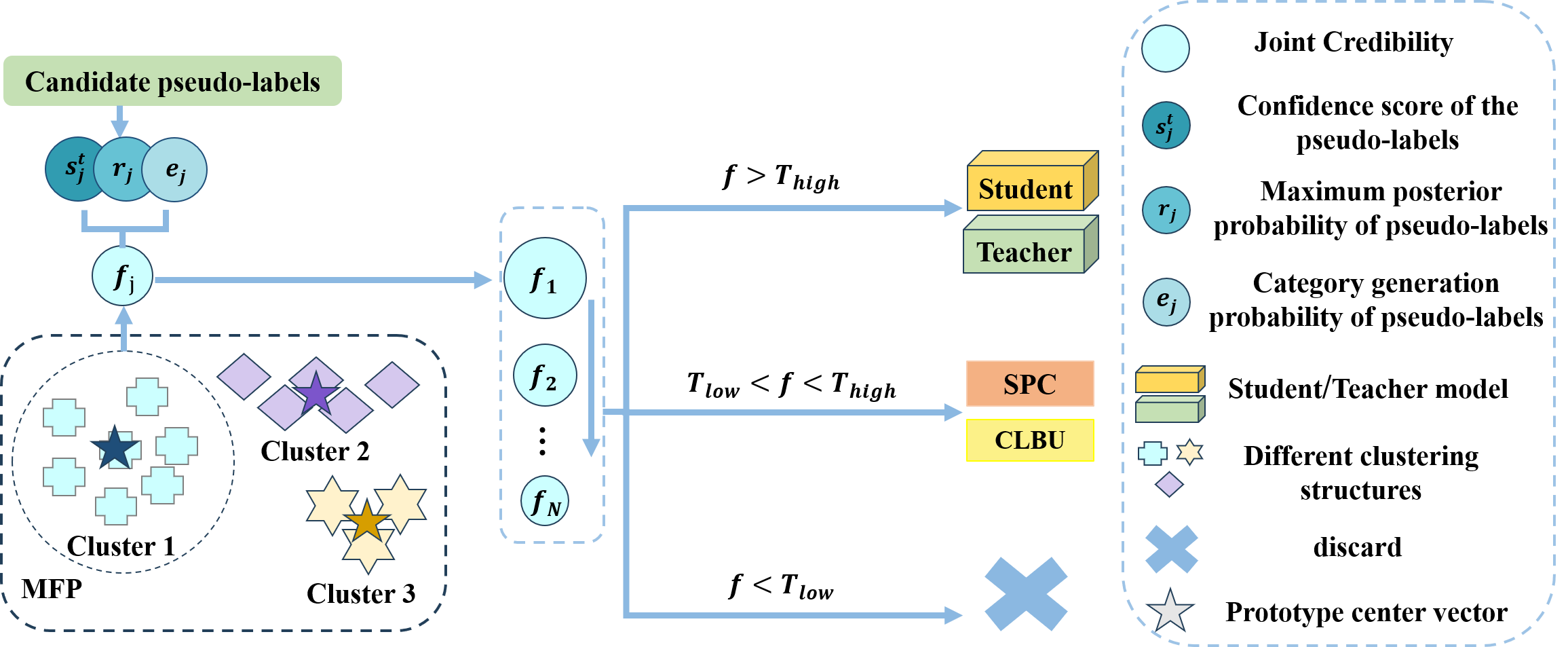}
\caption{Workflow of the MSP module.
$s_j^t$ represents the teacher model's confidence score for the pseudo-label. 
$r_j$ represents the maximum posterior probability between the pseudo-label's multi-dimensional feature vector and the $k$-th prototype. 
$e_j$ represents the class-conditional generation probability for the predicted class.
These scores form the combined credibility score $f_j$.
Different clusters represent distinct prototypes in the MFP offline multi-dimensional prototype embedding space.
We rank confidence scores \(f_j\) between candidate pseudo-label features and offline prototypes, applying dual thresholds to assess pseudo-label reliability.}
\label{fig4}
\end{figure}

It is crucial to establish a statistically reliable criterion during pseudo-label generation to ensure training stability and detection accuracy.
By integrating detector confidence with the offline prototype bank, we achieve reliable pseudo-label filtering, as illustrated in Figure \ref{fig4}.

Specifically, let the teacher-generated candidate pseudo-label set be
\begin{equation}
R_u^t=\{(b_j^t,y_j^t,s_j^t)\}_{j=1}^{M}.
\end{equation}
where, $b_j^t$ denotes the predicted box.
$y_j^t$ denotes the predicted class.
$s_j^t$ denotes the confidence score.
$M$ denotes the candidate number.
Following Section~\ref{subsec5_1}, we construct the multidimensional feature vector $\xi_j$ for each candidate.
This vector is aligned with the offline prototype space.
We then use fixed offline $\pi_k$, $m_k$, and $\Sigma_k$.
These parameters compute posterior responsibilities and class-conditional generation probabilities.
They quantify structural affiliation between candidates and offline prototype patterns.
For the prototype set associated with class $y_j^t$,
\begin{equation}
P_{(y_j^t)}=\{\pi_k,m_k,\Sigma_k\}_{k=1}^{K}.
\end{equation}

We compute the posterior responsibility $\gamma_{jk}$ between $\xi_j$ and the $k$-th prototype.
Its maximum value $r_j$ is used for local pattern discrimination.
\begin{equation}
\gamma_{jk}=\frac{\pi_k N(\xi_j|m_k,\Sigma_k)}{\sum_{k=1}^{K}\pi_k N(\xi_j|m_k,\Sigma_k)}.
\end{equation}

\begin{equation}
r_j=\max_{K}\gamma_{jk}.
\end{equation}

$r_j$ alone cannot determine whether the sample matches the full class distribution.
We therefore further introduce a global distribution-consistency constraint.
First, we compute the class-conditional generation probability under $y_j^t$.
\begin{equation}
\hat{p}(\xi_j|y_j^t)=\sum_{k=1}^{K}\pi_k N(\xi_j|m_k,\Sigma_k).
\end{equation}

This probability evaluates whether the sample lies within the real class distribution.
It reflects global plausibility.
We transform $\hat{p}(\xi_j|y_j^t)$ into logarithmic form.
We then apply intra-class min-max normalization to obtain $p_j$, where $p_j\in[0,1]$.
Based on $p_j$, we compute the global distribution-consistency score as
\begin{equation}
e_j=\exp(p_j).
\end{equation}

We finally define the joint reliability score of each candidate as
\begin{equation}
f_j=(s_j^t)^\alpha (r_j)^\beta (e_j)^{1-\alpha-\beta}, \alpha,\beta\in[0,1], \alpha+\beta\leq 1.
\end{equation}
where, $\alpha$ and $\beta$ are balancing weights (details in Section~\ref{subsubsec6_4_6}).
Compared with additive weighting, the product form better matches conjunctive pseudo-label screening logic.
For category $c$, let $f^c$ denote the score set $\{f_j \mid y_j^t=c\}$.
Its quantile thresholds are defined as
\begin{equation}
T_{\mathrm{high}}=Q_{0.9}(f^c), \quad T_{\mathrm{low}}=Q_{0.65}(f^c).
\end{equation}
where, $Q_{0.9}$ and $Q_{0.65}$ denote the 90th and 65th percentiles within each class.
When $f_j \geq T_{\mathrm{high}}$, the sample is treated as highly reliable.
These samples are directly used for online training.

When $f_j < T_{\mathrm{high}}$, the feature deviates from learned prototype patterns.
To reuse potentially valuable samples after optimization, we introduce the low threshold $T_{\mathrm{low}}$.
When $f_j < T_{\mathrm{low}}$, the sample is treated as low-confidence.
These samples are discarded directly.

When $T_{\mathrm{low}} \leq f_j < T_{\mathrm{high}}$, the sample falls into the ambiguous interval.
In the next subsection, these samples serve as the query set.
They are optimized indirectly by the probabilistic alignment loss.
This strategy improves training stability and recall under multiple pseudo-label safeguards.

\subsection{Structure-guided Prototype Consistency (SPC)}
\label{subsec5_3}

\begin{figure}
\centering
\includegraphics[width=1.0\linewidth,height=1.0\textheight,keepaspectratio]{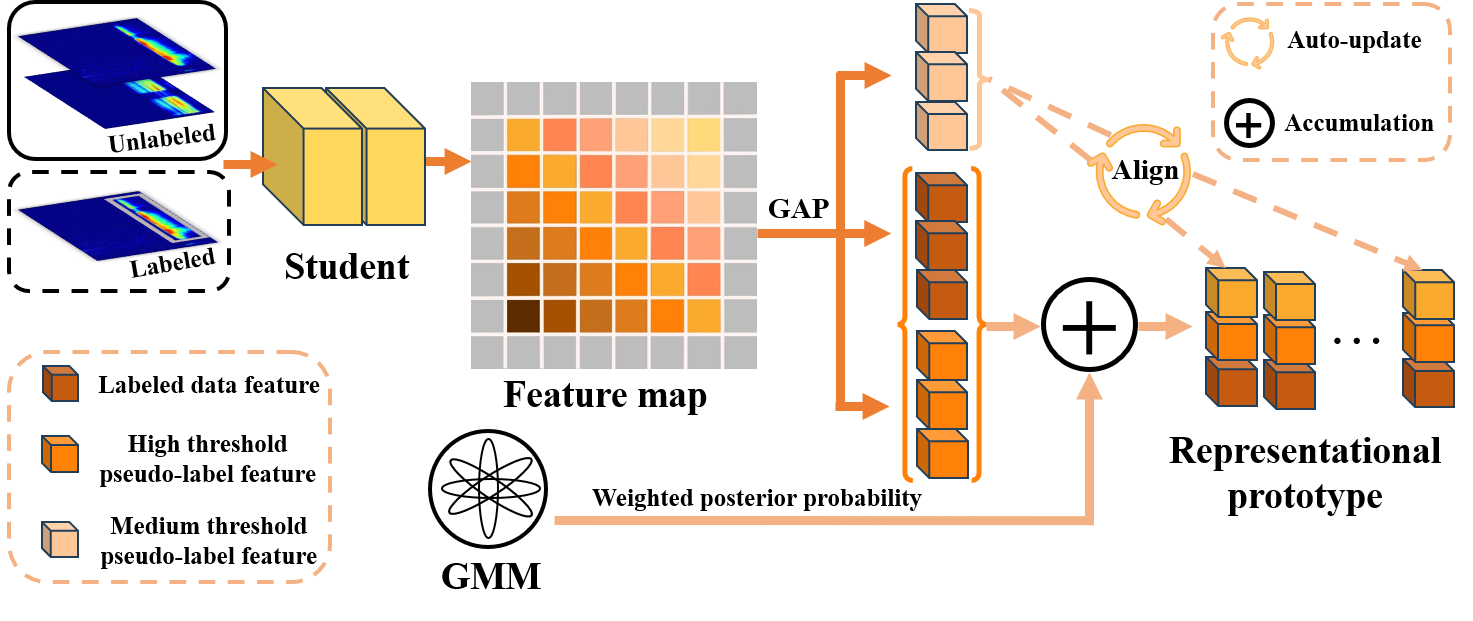}
\caption{The principle of instance-level representation alignment for SPC Module.
In this module, we combine high-confidence embeddings with labeled embeddings to construct representative prototypes.
Medium-confidence embeddings are progressively aligned toward these prototypes through feature-space learning.}
\label{fig5}
\end{figure}

Unlabeled candidates in radio spectral detection exhibit substantial uncertainty.
Conventional pseudo-labeling faces dual challenges: weak bursts are threshold-truncated, while structural noise causes cascading false labels.
Motivated by this, we introduce prototype-aware contrastive consistency \citep{Lin2024} and propose structure-guided prototype consistency.
As shown in Figure \ref{fig5}, \SPCLink leverages offline GMM posterior responsibilities to construct robust prototypes in the deep embedding space.

In the aforementioned E-step, posterior assignment probabilities for each mixture component are obtained for every sample.
We introduce these soft assignments into the deep feature space to construct representative prototypes.

Specifically, let $z$ denote the instance-level representation from the student decoder.
According to Section~\ref{subsec5_2}, we divide $z$ into three sets.
\begin{equation}
\left\{
\begin{aligned}
Z_c^l &= \{z_i^l|y_i=c\}, \quad \text{labeled}\\
Z_c^{(u,h)} &= \{z_j^{(u,h)}|y_j^t=c\}, \quad f_j \geq T_{\mathrm{high}}, \\
Z_c^{(u,m)} &= \{z_j^{(u,m)}\}, \quad T_{\mathrm{low}} \leq f_j < T_{\mathrm{high}}.
\end{aligned}
\right.
\end{equation}

Let the support set of class $c$ be $Z_c^{\sup}=Z_c^l\cup Z_c^{(u,h)}$.
We use labeled and high-confidence embeddings to define the $k$-th prototype.
\begin{equation}
q_{(c,k)}=\frac{\sum_{z_i\in Z_c^{\sup}} w_i \gamma_{ik} z_i}{\sum_{z_i\in Z_c^{\sup}} w_i \gamma_{ik}}.
\end{equation}
where, $\gamma_{ik}$ is the posterior responsibility from offline GMM.
The sample reliability weight $w_i$ is defined as
\begin{equation}
w_i=
\left\{
\begin{aligned}
1, & \quad z_i\in Z_c^l, \\
f_i, & \quad z_i\in Z_c^{(u,h)}.
\end{aligned}
\right.
\end{equation}

Building on this, we further transforms the prototype alignment process into a "support-query" structure.
The support set provides stable structural anchors.
The medium-confidence query set drives fine-grained discriminative learning.
Accordingly, the query-level alignment loss is defined as
\begin{equation}
L_{\mathrm{align}}=-\sum_{j\in Z_c^{(u,m)}}\sum_{k=1}^{K}\gamma_{jk}
\log\frac{\exp(\mathrm{sim}(\bar{z}_j,\bar{q}_{(c,k)})/\tau_a)}
{\sum_{k'=1}^{K}\exp(\mathrm{sim}(\bar{z}_j,\bar{q}_{(c,k')})/\tau_a)}.
\end{equation}
where, $\mathrm{sim}$ denotes the similarity function.
$\bar{z}_j$ and $\bar{q}_{(c,k)}$ denote normalized query and prototype vectors.
$\tau_a$ is the temperature parameter.
Meanwhile, we further impose a prototype-level contrastive constraint.
This constraint enhances intraclass structural continuity and preserves interclass separability.

\begin{figure}
\centering
\includegraphics[width=1.0\linewidth,height=1.0\textheight,keepaspectratio]{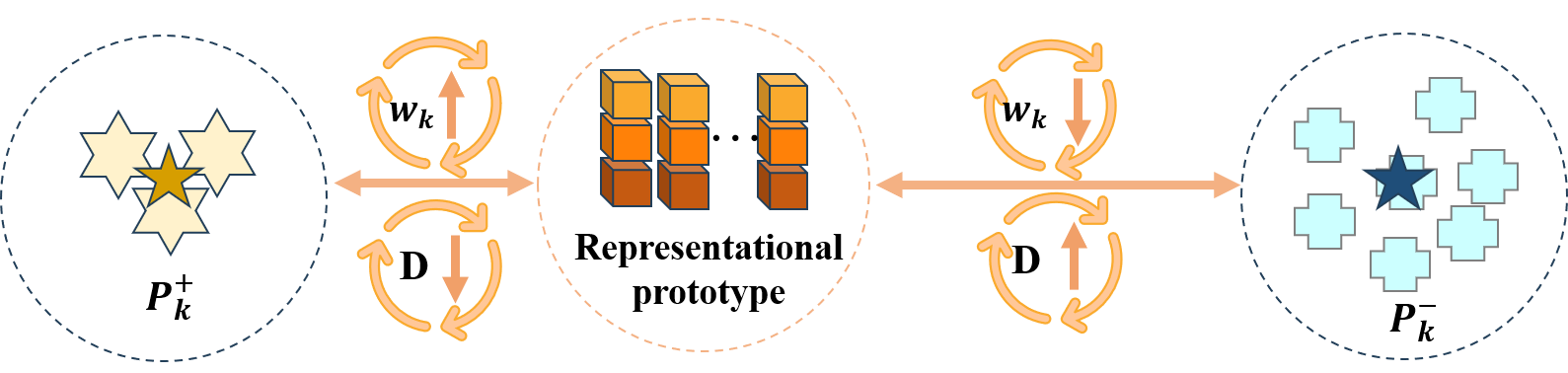}
\caption{The principle of prototype-based contrastive constraints in SPC Module.
 $P_k^+$ and $P_k^-$ denote same-class positive and cross-class negative prototype sets.
 $w_k$ denotes the uncertainty weight. 
 $D$ represents the distance in the feature space between the prototype and the sets of positive and negative prototypes.
 During training, prototypes adaptively optimize weights, attracting similar prototypes and separating dissimilar ones.}
\label{fig6}
\end{figure}

As shown in Figure \ref{fig6}, we define $q_{(c,k)}$ as the anchor prototype.
$q_r$ denotes positive prototypes from the same class but different modes.
$q_s$ denotes negative prototypes from other classes.
$P_k^+$ and $P_k^-$ denote the positive and negative prototype sets.
$\tau_p$ is the contrastive temperature parameter.
Its formulation is
\begin{equation}
\begin{aligned}
L_{\mathrm{proto}}(q_{(c,k)})=
&-\log
\frac{\sum_{q_r\in P_k^+}\exp(\mathrm{sim}(q_{(c,k)},q_r)/\tau_p)}
{\sum_{q_r\in P_k^+}\exp(\mathrm{sim}(q_{(c,k)},q_r)/\tau_p)+{}} \\
&\frac{{}\sum_{q_r\in P_k^-}\exp(\mathrm{sim}(q_{(c,k)},q_r)/\tau_p)}.
\end{aligned}
\end{equation}

This contrastive loss enhances intra-class prototype similarity while reducing inter-class similarity, preserving multidimensional structures and preventing category collapse.
However, ambiguous prototype assignments inevitably arise in practice, degrading optimization stability.
To address this issue, we introduce an uncertainty-aware adaptive weighting mechanism.
Specifically, let $\rho_{(c,k)}$ denote the posterior distribution of the $k$-th prototype in class $c$.
$\delta$ is a numerical stabilization constant.
For labeled and high-confidence samples, we compute the entropy as
\begin{equation}
\varepsilon_k=-\frac{1}{\log C}\sum_h \rho_{(c,k)}\log(\rho_{(c,k)}+\delta).
\end{equation}

We then define the weight as $w_k=\exp(-\varepsilon_k)$.
Low $\varepsilon_k$ indicates strong structural consistency of the corresponding burst pattern.
High $\varepsilon_k$ indicates noise, mixed structures, or incomplete burst events.
The final prototype contrastive loss is
\begin{equation}
L_{\mathrm{proto}}^*=\frac{1}{\sum_k w_k}\sum_k w_k \cdot L_{\mathrm{proto}}(q_{(c,k)}).
\end{equation}

As prototype uncertainty increases, the exponential weight rapidly suppresses unreliable prototype contributions.

\subsection{Consensus learning mechanism based on uncertainty(CLBU)}
\label{subsec5_4}

After prototype-aware contrastive learning, the model establishes an initial class structure in the embedding space.
The baseline cross-view query consistency loss is defined as
\begin{equation}
L_c=\frac{1}{N}\sum_i \left\|\hat{o}_i^s-\operatorname{detach}(\hat{o}_i^t)\right\|^2.
\end{equation}
where, $\hat{o}_i^s$ and $\hat{o}_i^t$ denote student and teacher query representations across views.
$N$ denotes the number of valid queries.
In practice, noise and weak bursts often induce ambiguous predictions.
This uncertainty usually yields nearly uniform class probabilities.

\begin{figure}
\centering
\includegraphics[width=1.0\linewidth,height=1.0\textheight,keepaspectratio]{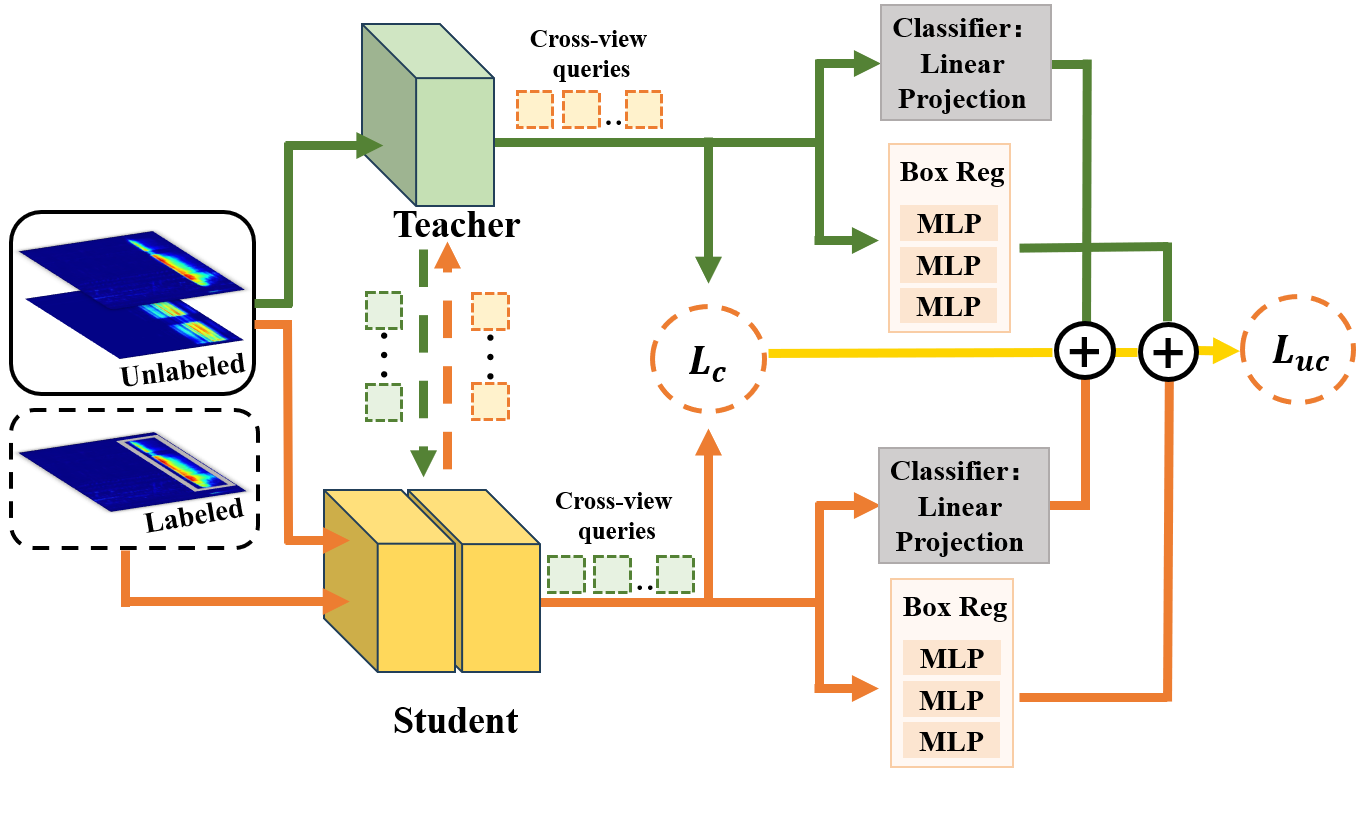}
\caption{The principle of CLBU module.
$L_c$ represents the consistency loss for cross-view query vectors.
The classification uncertainty entropy and regression uncertainty scores from both the student and teacher models are linearly weighted and fused with $L_c$ to form $L_{uc}$.
Thereby calibrating the confidence of unlabeled samples.}
\label{fig7}
\end{figure}

To calibrate unlabeled-sample confidence and suppress noisy gradients, we introduce a joint uncertainty-weighting mechanism.
Without control, such samples severely destabilize semi-supervised optimization.
This mechanism jointly models classification and localization uncertainty, as shown in Figure \ref{fig7}.
Specifically, let the class probability distribution be $\psi=\{\psi_1,\psi_2,\ldots,\psi_C\}$.
For the $i$-th query, teacher and student predictions are denoted by $\psi_i^t$ and $\psi_i^s$.
The probability that query $i$ belongs to class $h$ is denoted by $\psi_{(h,i)}$.
It satisfies
\begin{equation}
\sum_{h=1}^{C}\psi_{(h,i)}=1.
\end{equation}
where, $C$ is the total number of categories.
$\phi$ is a weighting coefficient, set to $0.1$ in experiments.
We define class uncertainty as the normalized entropy
\begin{equation}
H_i=-\frac{1}{\log C}\sum_{h=1}^{C}\psi_{(h,i)}\log(\psi_{(h,i)}+\phi).
\end{equation}

We further introduce scale-invariant localization uncertainty to reduce localization errors.
GIoU captures overlap, enclosing geometry, and non-overlap relations simultaneously.
It is therefore suitable for burst localization consistency under varying observational conditions.
Let $b_i^t$ and $b_i^s$ denote teacher and student predicted boxes for the same query.
The box uncertainty is defined as
\begin{equation}
U_i^{\mathrm{box}}=\frac{1-\mathrm{GIoU}(b_i^s,\operatorname{detach}(b_i^t))}{2}, \quad U_i^{\mathrm{box}}\in[0,1].
\end{equation}

Let $\chi$ denote the balancing coefficient (details in Section \ref{subsubsec6_4_8}).
To preserve additive interpretability, we fuse classification and localization uncertainty linearly.
The joint risk score is defined as
\begin{equation}
u_i=H_i+\chi U_i^{\mathrm{box}}.
\end{equation}

We then map the joint risk score into a continuous weight
\begin{equation}
\bar{w}_i=\exp(-u_i/\tau_u).
\end{equation}
where, $\tau_u$ is the temperature parameter(details in Section \ref{subsubsec6_4_8}).
It controls the smoothness of the uncertainty penalty.
To avoid global weight collapse under universally uncertain samples, we introduce the lower bound $w_{\min}$ (details in Section \ref{subsubsec6_4_8}).
The final consistency weight is defined as
\begin{equation}
w_i=w_{\min}+(1-w_{\min})\bar{w}_i/\max_j(\bar{w}_j+\epsilon).
\end{equation}
where, $\epsilon$ is a small numerical stabilization constant.
It prevents zero denominators.
This mechanism extends conventional consistency into confidence-weighted consistency learning.
It reduces noise propagation while exploiting unlabeled data effectively.
Accordingly, the consistency loss between student and teacher outputs is defined as
\begin{equation}
L_{uc}=\frac{1}{\sum_i w_i}\sum_i w_i \left\|\hat{o}_i^s-\operatorname{detach}(\hat{o}_i^t)\right\|_2^2.
\end{equation}

Query correspondence is established through matching between teacher pseudo-labels and student predictions.
This constraint provides soft supervision from teacher outputs.
It also improves unlabeled-data utilization.
The baseline adopts a two-stage training strategy for stable query semantic alignment.
Its overall objective is written as
\begin{equation}
L=\mathbb{I}(t\leq T^1)L_{\mathrm{sup}}^{o2m}+w_u L_{\mathrm{unsup}}^{o2m}+\mathbb{I}(t>T^1)L_{\mathrm{sup}}^{o2o}+w_u L_{\mathrm{unsup}}^{o2o}+w_c L_c.
\end{equation}
where, $t$ denotes the training iteration.
$T^1$ denotes the switching threshold between one-to-many and one-to-one stages.
$L_{\mathrm{sup}}^{o2m}$ and $L_{\mathrm{sup}}^{o2o}$ denote supervised detection losses in two stages.
They usually contain classification and box regression terms.
$L_{\mathrm{unsup}}^{o2m}$ and $L_{\mathrm{unsup}}^{o2o}$ denote pseudo-label-based unsupervised losses.
They mine latent structural information from unlabeled data.
After integrating all proposed components, the final objective is
\begin{equation}
\begin{aligned}
L_{\mathrm{total}}={}&\mathbb{I}(t\leq T^1)L_{\mathrm{sup}}^{o2m}+w_u L_{\mathrm{unsup}}^{o2m} \\
&+\mathbb{I}(t>T^1)L_{\mathrm{sup}}^{o2o}+w_u L_{\mathrm{unsup}}^{o2o}+\lambda_a L_{\mathrm{align}}+\lambda_p L_{\mathrm{proto}}^*+\lambda_c L_{uc}.
\end{aligned}
\end{equation}
where, $\lambda_a$ controls the influence of prototype alignment on student embedding learning.
$\lambda_p$ constrains the discriminability of the prototype space.
$\lambda_c$ regulates the optimization contribution of consistency learning on unlabeled data (details in Section \ref{subsubsec6_4_8}).

\section{Experiment}
\label{sec6}

This chapter details the experiments conducted in this study, covering datasets and evaluation metrics, implementation details, comparisons with state-of-the-art methods, as well as module analysis and ablation studies. 
We comprehensively evaluate our method across several dimensions, including detection accuracy, capability in recognizing long-tail categories, training stability, and the contributions of core modules.
In Sections~\ref{subsec6_1} and \ref{subsec6_2}, we describe the experimental hardware and software configurations and the evaluation metrics.
In Section~\ref{subsec6_3}, we conduct a comprehensive performance comparison between the proposed MGSDETR4SRB model and various state-of-the-art semi-supervised object detectors.
In Section~\ref{subsec6_4}, we deeply analyze the individual and synergistic effects of key modules (\MSPLink, \SPCLink, and \CLBULink) through ablation studies.

\subsection{Experimental Software and Hardware Environment and Setup}
\label{subsec6_1}

To ensure fairness, all experiments in this study were conducted under a unified hardware and software environment. 
The hardware platform was configured with an Intel Core i5-13400F processor, a single NVIDIA GeForce RTX 4090 GPU (24 GB VRAM), and 64 GB of system memory. 
The software environment was based on the Ubuntu Linux operating system, utilizing the PyTorch deep learning framework (with CUDA support) and the MMDetection object detection codebase.

The model weights used in this study are a locally fine-tuned version of the COCO pre-trained weights obtained from the official website. 
During training, the batch size was set to 5, and the ratio of labeled to unlabeled data was 2:3. AdamW was employed as the optimizer, with a learning rate of 0.0005 and a learning rate decay coefficient of 0.0001. 
The teacher model was updated using Exponential Moving Average (EMA) with a momentum coefficient of 0.999, and the weight for the unsupervised loss was set to 1.5.

\subsection{Evaluation Metrics}
\label{subsec6_2}

This paper employs the two most fundamental quantitative evaluation metrics in the field of object detection: Mean Average Precision (mAP) and Recall.
Considering SRB regions as medium-scale objects in dynamic spectra, their boundaries often exhibit blurred transitions under strong background radiation.
We primarily adopt mean Average Precision at IoU=0.5 ($mAP_{50}$) as the main evaluation metric.
Recall is further introduced in ablation and error analyses to assess weak-signal event detection capability.

Before computing these metrics, we first define four confusion-matrix elements through spatial overlap.
These elements are True Positives (TP), False Positives (FP), False Negatives (FN), and True Negatives (TN).
In object detection, TN is usually excluded because the background region is effectively unbounded.
Precision denotes the proportion of predicted bursts that are true burst events.
It reflects the model's resistance to background noise and spurious signal interference.
Its formulation is
\begin{equation}
\mathrm{Precision}=\frac{TP}{TP+FP}.
\end{equation}

Recall denotes the proportion of real burst instances that are successfully detected and classified.
For weak bursts with extremely low signal-to-noise ratios, higher Recall indicates fewer missed true events.
Its formulation is
\begin{equation}
\mathrm{Recall}=\frac{TP}{TP+FN}.
\end{equation}

The core spatial metric for box matching is the Intersection over Union (IoU).
IoU measures the intersection area divided by the union area of predicted and annotated boxes.
It quantifies boundary localization accuracy for burst regions.
Higher IoU indicates stronger overlap between predicted contours and real radiation extents.
Its mathematical definition is
\begin{equation}
\mathrm{IoU}=\frac{TP}{TP+FP+FN}.
\end{equation}

Average Precision (AP) is one of the most widely used metrics in object detection.
Its essence is the integral area under the Precision-Recall curve.
For the $i$-th burst category, AP is defined as
\begin{equation}
AP_i=\int_{0}^{1}\mathrm{Precision}(\mathrm{Recall})\, d(\mathrm{Recall}).
\end{equation}

The arithmetic mean of all category-level AP values yields Mean Average Precision (mAP).
When the IoU threshold for TP assignment is fixed at $0.5$, we obtain the main metric $mAP_{50}$.
Let $N$ denote the total number of categories in the dataset.
Its definition is
\begin{equation}
mAP_{50}=\frac{1}{N}\sum_{i=1}^{N}AP_i|_{(\mathrm{IoU}=0.5)}.
\end{equation}

In the following sections, $mAP_{50}$ serves as the primary criterion for quantitative comparison.
In ablation studies, Recall further reveals each module's contribution to weak-signal miss reduction.
We further analyze module contributions to mitigating weak-signal miss detection using Recall in the ablation study.

\subsection{Comparative Analysis of Models}
\label{subsec6_3}

In this section, we compare MGSDETR4SRB with representative semi-supervised detectors, classical baselines, and state-of-the-art models on our dataset (Section~\ref{sec4}, Table~\ref{tab1}).
The models used for comparison include: 
(1) The classic single-stage, fixed-threshold, densely supervised model Dense Teacher, and Consistent-Teacher, a pseudo-label consistency correction model incorporating dynamic thresholds;
(2) Unbiased Teacher, a classic two-stage model utilizing teacher momentum updates;
(3) Recent DETR-based end-to-end detectors, including Omni-DETR, Semi-DETR, and Sparse Semi-DETR, incorporate one-to-one and one-to-many matching mechanisms (details in Section~\ref{subsec2_2}).
To validate effectiveness under limited-label scenarios, we evaluate methods with 1\%, 5\%, and 10\% annotated data.
All models are trained and evaluated under identical experimental settings for fair comparison.

\begin{table*}[t]
\centering
\caption{Comparison with representative SSOD models.}
\label{tab2}
\scriptsize
\setlength{\tabcolsep}{4pt}
\renewcommand{\arraystretch}{1.15}
\begin{tabular}{@{}lllcccccc@{}}
\toprule
Category & Model & Labeled & \multicolumn{6}{c}{$mAP_{50}$} \\
\cmidrule(lr){4-9}
 &  &  & Average & II & III & IIIs & IV & V \\
\midrule
\multirow{3}{*}{One-stage}
& \multirow{3}{*}{Dense Teacher}
& 1\%  & 0.771 & 0.767 & 0.721 & 0.755 & 0.830 & 0.781 \\
&  & 5\%  & 0.775 & 0.779 & 0.720 & 0.757 & 0.833 & 0.788 \\
&  & 10\% & 0.786 & 0.802 & 0.727 & 0.761 & 0.843 & 0.798 \\
\cmidrule(lr){2-9}
\multirow{3}{*}{}
& \multirow{3}{*}{Consistent-Teacher}
& 1\%  & 0.776 & 0.781 & 0.737 & 0.757 & 0.829 & 0.774 \\
&  & 5\%  & 0.782 & 0.785 & 0.742 & 0.760 & 0.833 & 0.790 \\
&  & 10\% & 0.790 & 0.789 & 0.757 & 0.773 & 0.837 & 0.795 \\
\midrule
\multirow{3}{*}{Two-stage}
& \multirow{3}{*}{Unbiased Teacher}
& 1\%  & 0.772 & 0.774 & 0.724 & 0.752 & 0.832 & 0.780 \\
&  & 5\%  & 0.781 & 0.780 & 0.726 & 0.756 & 0.853 & 0.789 \\
&  & 10\% & 0.793 & 0.793 & 0.737 & 0.763 & 0.862 & 0.810 \\
\midrule
\multirow{3}{*}{End-to-end}
& \multirow{3}{*}{Omni-DETR}
& 1\%  & 0.772 & 0.765 & 0.812 & 0.735 & 0.746 & 0.801 \\
&  & 5\%  & 0.777 & 0.767 & 0.819 & 0.741 & 0.759 & 0.798 \\
&  & 10\% & 0.784 & 0.774 & 0.821 & 0.756 & 0.766 & 0.805 \\
\cmidrule(lr){2-9}
\multirow{3}{*}{}
& \multirow{3}{*}{Semi-DETR}
& 1\%  & 0.807 & 0.791 & 0.837 & 0.776 & 0.801 & 0.830 \\
&  & 5\%  & 0.817 & 0.801 & 0.855 & 0.780 & 0.803 & 0.844 \\
&  & 10\% & 0.843 & 0.832 & 0.879 & 0.803 & 0.834 & 0.868 \\
\cmidrule(lr){2-9}
\multirow{3}{*}{}
& \multirow{3}{*}{Sparse Semi-DETR}
& 1\%  & 0.808 & 0.793 & 0.841 & 0.773 & 0.802 & 0.833 \\
&  & 5\%  & 0.815 & 0.807 & 0.845 & 0.781 & 0.805 & 0.839 \\
&  & 10\% & 0.846 & 0.836 & 0.881 & 0.806 & 0.836 & 0.872 \\
\cmidrule(lr){2-9}
\multirow{3}{*}{}
& \multirow{3}{*}{MGSDETR4SRB (Ours)}
& 1\%  & 0.853 & 0.792 & 0.889 & 0.831 & 0.872 & 0.883 \\
&  & 5\%  & 0.862 & 0.811 & 0.897 & 0.839 & 0.876 & 0.889 \\
&  & 10\% & \textbf{0.879} & \textbf{0.855} & \textbf{0.912} & \textbf{0.850} & \textbf{0.884} & \textbf{0.895} \\
\bottomrule
\end{tabular}
\end{table*}

As shown in Table~\ref{tab2}, MGSDETR4SRB consistently surpasses existing SOTA semi-supervised detectors under identical experimental settings.
Our model achieves superior mAP and class-wise accuracy under 1\%, 5\%, and 10\% labels,compared with Faster R-CNN-based one-stage and two-stage detectors.
Most SRB events are medium-scale, while Type III exhibits large intra-class variations, scale diversity, and noise-like patterns.
Through joint \SPCLink\ and \CLBULink\ optimization, prototype-representation alignment is enhanced, improving intra-class discrimination and training stability.
For Type III, our model improves detection accuracy by 16.2\%, 13.2\%, and 15.2\%, achieving 91.2\% under 10\% labels.

\begin{figure}
\centering
\includegraphics[width=0.80\linewidth,height=0.6\textheight,keepaspectratio]{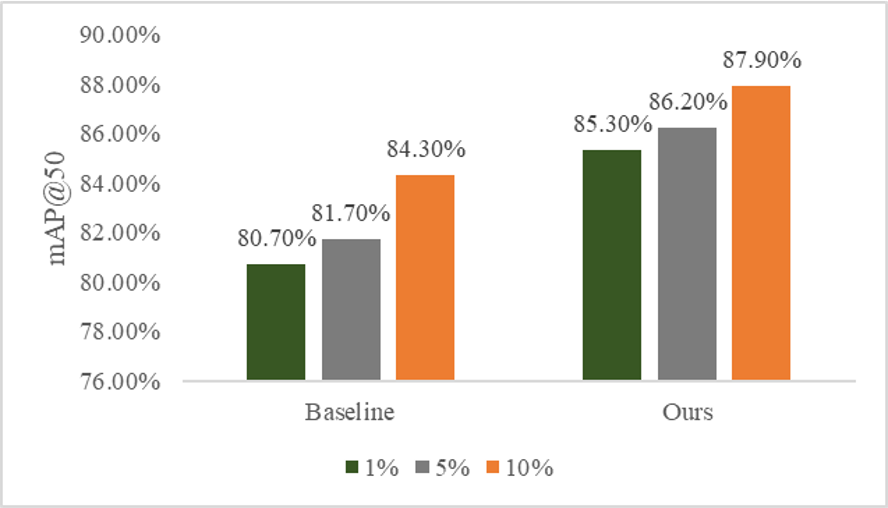}
\caption{Comparison of $mAP_{50}$ performance between Ours and the Semi-DETR baseline}
\label{fig8}
\end{figure}

As shown in Figure~\ref{fig8}, MGSDETR4SRB consistently outperforms Semi-DETR across all annotation ratios in detection accuracy.
This improvement benefits from offline multi-dimensional prototypes providing rich semantic and discriminative features for online detection.
For tail class Type IV, \MSPLink-filtered pseudo-labels and \CLBULink-stabilized training substantially alleviate baseline overfitting.
Under 1\%, 5\%, and 10\% annotations, MGSDETR4SRB improves detection accuracy by 7.1\%, 7.3\%, and 5.0\%.

\begin{figure}
\centering
\includegraphics[width=1.0\linewidth,height=0.75\textheight,keepaspectratio]{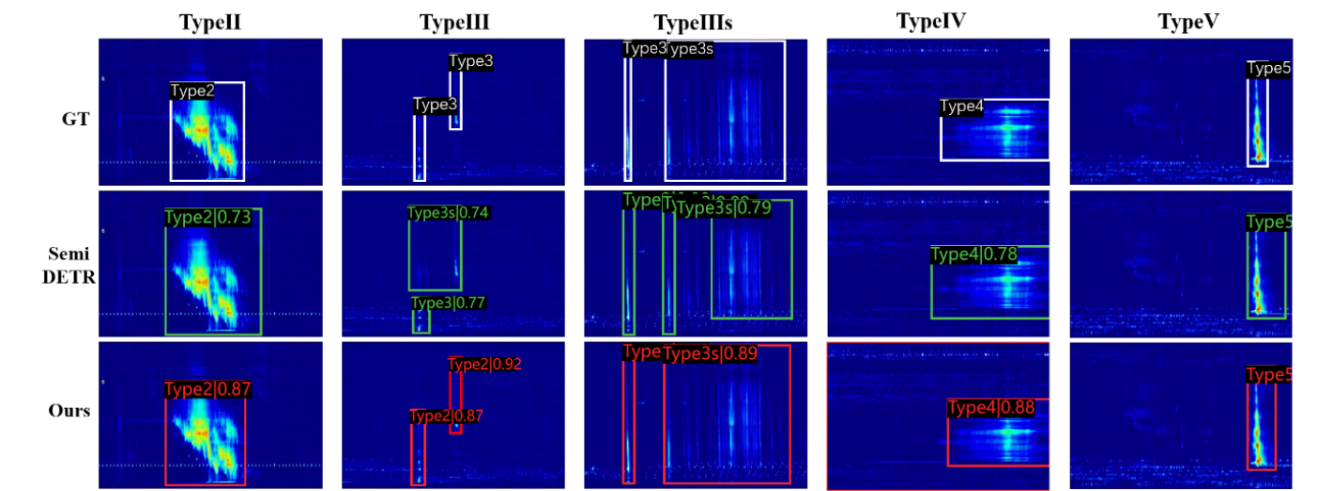}
\caption{Detection results for SRB of Types II, III, IIIs, IV, and V.}
\label{fig9}
\end{figure}

In Figure~\ref{fig9}, we show a visual comparison between the baseline model (Semi-DETR) and the proposed model (MGSDETR4SRB), with the first row showing the ground-truth annotations.
The proposed model demonstrates significantly higher detection accuracy across various categories compared to the baseline model.
Specifically, the baseline model exhibited false positives and false negatives for the Type III and Type III-s categories.
The proposed method achieved detection results closely matching ground-truth annotations for the misidentified Type III sample shown in the second column.

\begin{figure}
\centering
\includegraphics[width=0.9\linewidth,height=0.75\textheight,keepaspectratio]{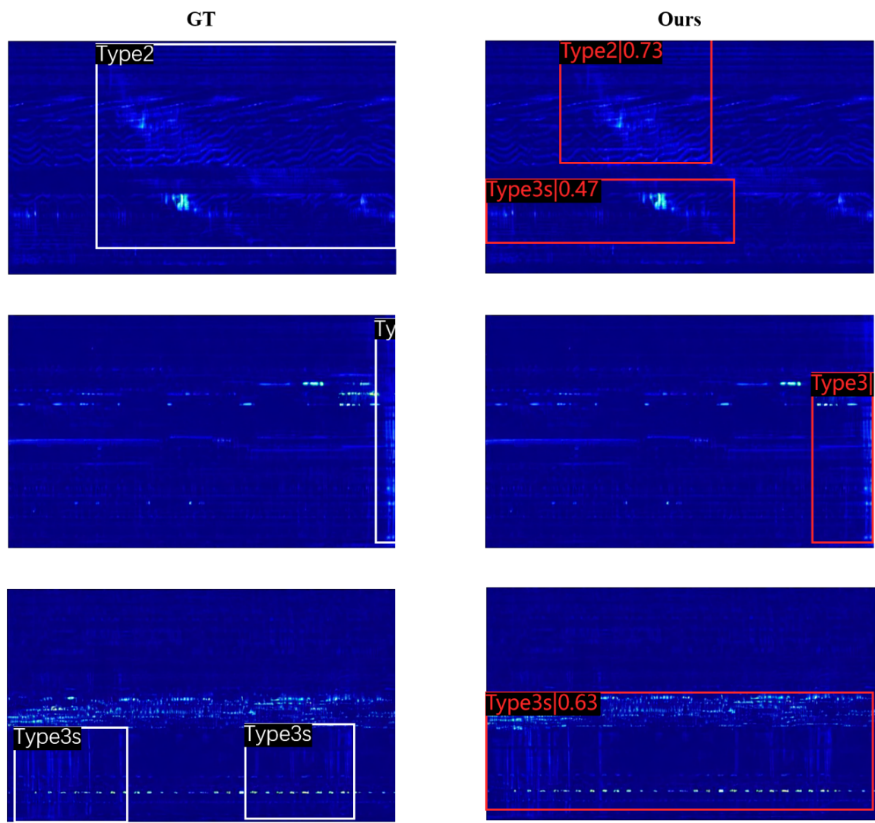}
\caption{Detection results for low confidence samples.}
\label{fig10}
\end{figure}

Detection performance for Type II and Type III-s using the same end-to-end model is generally slightly lower than for other categories. 
Figure~\ref{fig10} shows some examples with low confidence scores.
The first column of the figure displays real annotated samples, while the second column shows low-confidence samples from the student model; the first row presents Type II samples, and the second and third rows show Type III samples.
The degraded performance on these classes is attributed to abundant weak signals and ambiguous boundaries within the samples.
Complex burst structures easily resemble noise, causing the model to focus on irrelevant regions during training.
Despite these challenges, our model accurately separates noise interference and localizes true burst regions guided by multi-dimensional structural prototypes, achieving 87.9\% accuracy.

\subsection{Ablation study}
\label{subsec6_4}

This section investigates the individual contributions and synergistic effects of each proposed module through controlled ablation experiments.
We analyze the effectiveness of the \MSPLink\ module (details in Section~\ref{subsubsec6_4_1}), \SPCLink\ module (details in Section~\ref{subsubsec6_4_2}), and \CLBULink\ module (details in Section~\ref{subsubsec6_4_3}) individually, and subsequently conduct comparative ablation experiments involving different parameters (details in Section~\ref{subsubsec6_4_4}).
The results of the ablation studies for the modules are summarized in Table~\ref{tab3}. 
We compared different module combinations using $mAP_{50}$ and module recall as comprehensive evaluation metrics.

\begin{table*}[t]
\centering
\caption{Results of module ablation experiments.}
\label{tab3}
\footnotesize
\setlength{\tabcolsep}{6pt}
\renewcommand{\arraystretch}{1.15}
\begin{tabular}{@{}cccccc@{}}
\toprule
Method & +MSP & +SPC & +CLBU & $mAP_{50}$ & Recall \\
\midrule
Baseline &  &  &  & 0.843 & 0.833 \\
 & \checkmark &  &  & 0.857 & 0.891 \\
 &  & \checkmark &  & 0.832 & 0.812 \\
 &  &  & \checkmark & 0.839 & 0.827 \\
 &  & \checkmark & \checkmark & 0.873 & 0.901 \\
 & \checkmark & \checkmark &  & 0.849 & 0.842 \\
Ours & \checkmark & \checkmark & \checkmark & \textbf{0.879} & \textbf{0.917} \\
\bottomrule
\end{tabular}
\end{table*}

\subsubsection{MSP module}
\label{subsubsec6_4_1}

In this paper, we reconstruct the \MSPLink\ reliability assessment mechanism for pseudo-labels using an offline, low-cost, multi-dimensional prototype library.
The \MSPLink\ module retains samples consistent with burst morphology, color statistics, and geometric directional patterns.
High-scoring candidates resembling noise or spurious signals in structure are removed.
Thereby effectively improving the purity of the supervision signals during model training.
The model's $mAP_{50}$ improved from 0.843 to 0.857.
The improvement in recall was even more significant, rising from 0.833 to 0.891 as illustrated in Table~\ref{tab3}.

\begin{figure}
\centering
\includegraphics[width=1.0\linewidth,height=0.75\textheight,keepaspectratio]{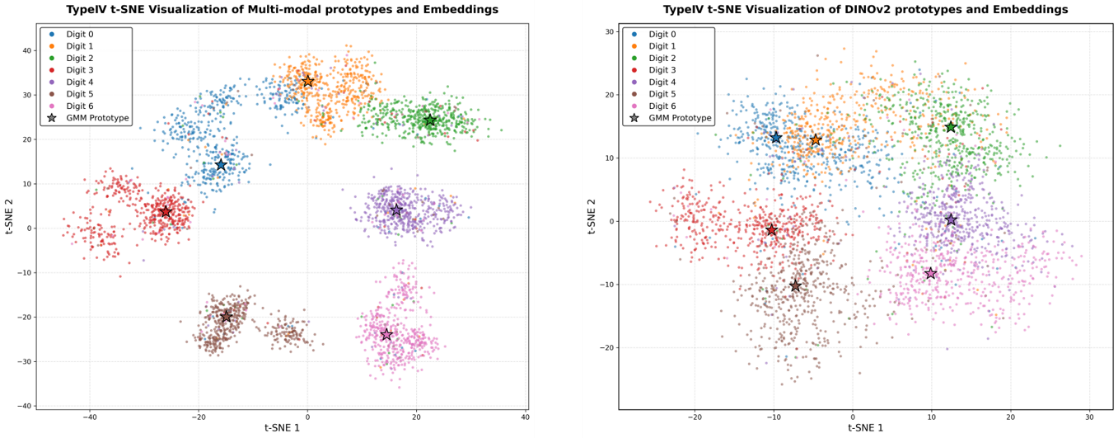}
\caption{t-SNE visualization of Type IV prototype.
Different colored points (digits) denote samples assigned to distinct Gaussian mixture sub-prototypes.
Five-pointed stars indicate prototype centers estimated by the GMM algorithm.
}
\label{fig11}
\end{figure}

This point can be further verified through the visualization of multi-dimensional prototype clustering. In Figure~\ref{fig11}, we specifically selected the Type IV prototype. 
As a typical category in the long tail of the data distribution, Type IV represents a "danger zone" where pseudo-labeling is highly prone to error.
For each category of sub-prototypes, we randomly sampled 500 query embeddings and generated t-SNE visualizations to illustrate the distribution of high-dimensional features.
The t-SNE visualization projects high-dimensional feature vectors into a two-dimensional space, revealing the model's discrimination capability for complex samples.

At the same time, when adjusting the joint confidence weights, we found that a smaller proportion of semantic features actually facilitates model learning.
Under identical data splits and hyperparameter settings, we further present clustering results using only semantic features to investigate this phenomenon.
Consistent with quantitative results, semantic-only prototype spaces exhibit severe cluster overlap and ambiguous boundaries among subclasses.
After integrating structural and statistical features in \MSPLink, high-quality pseudo-label embeddings rapidly converge toward their corresponding centers.
This explains the fundamental reason for our method's stable improvement in overall detection performance.

\subsubsection{SPC module}
\label{subsubsec6_4_2}

In Table~\ref{tab3}, we compared the model's results when using only the \SPCLink\ module against the final results obtained by combining it with the \MSPLink\ and \CLBULink\ modules.
Adding \SPCLink\ alone slightly reduced $mAP_{50}$ from 0.843 to 0.832, accompanied by a minor recall decrease.
After incorporating the \CLBULink\ module, the $mAP_{50}$ increased from the original 0.832 to 0.873, and the recall reached 0.901.
This result highlights the importance of the synergy between modules for the \SPCLink\ module.

Type III, Type III-s, and Type IV bursts exhibit multimodal distributions in drift rates, durations, and bandwidth expansions.
If a significant number of noisy samples are mixed into the pseudo-labels, the prototype constraints imposed by \SPCLink\ might instead pull certain query embeddings with ambiguous semantics in the wrong direction.
This consequently compromises training stability.
\SPCLink\ not only reduces prototype--sample distances but also preserves intra-class diversity through soft alignment.
With reliable prototype supervision, the model gains enhanced separability for complex burst morphologies.

Therefore, the model training becomes more stable after introducing the \CLBULink\ module to suppress the gradient contribution of low-quality labels(details in Figure~\ref{fig12} of Section~\ref{subsubsec6_4_3}).
After further incorporating \MSPLink, cleaner candidate samples are provided for \SPCLink\ optimization.
This achieves the optimal $mAP_{50}$ of 0.879 and the highest recall of 0.917.

\subsubsection{CLBU module}
\label{subsubsec6_4_3}

\begin{figure}
\centering
\includegraphics[width=0.95\linewidth,height=0.75\textheight,keepaspectratio]{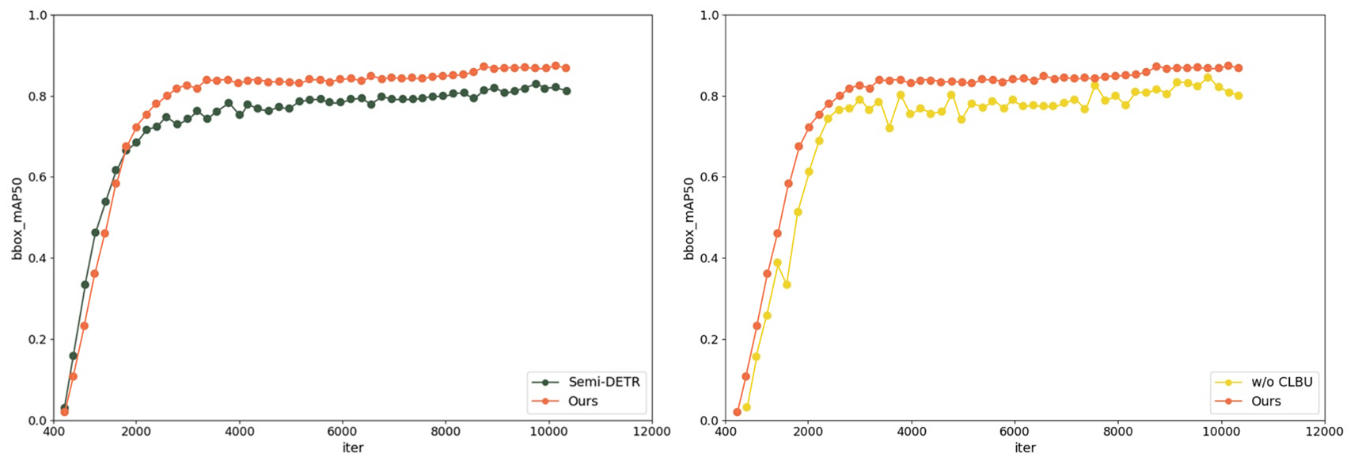}
\caption{Comparison of $mAP_{50}$ training curves for the baseline model, the proposed model, and models with and without the CLBU module.}
\label{fig12}
\end{figure}

In Table~\ref{tab3}, after introducing \CLBULink, $mAP_{50}$ and recall slightly decrease, as it targets training stability rather than immediate accuracy gains.
Its primary function is improving optimization stability and reducing training fluctuations.
Figure~\ref{fig12} presents the $mAP_{50}$ variation curves throughout the training process.
The left panel compares Semi-DETR and MGSDETR4SRB, while the right panel evaluates \CLBULink\ activation effects.

Our model exhibits fewer accuracy oscillations and achieves more stable convergence than the baseline, reaching optimal performance around 8000 iterations.
The left training curves show rapid early-stage $mAP_{50}$ increases for both models.
Under identical settings, the baseline suffers severe pseudo-label noise, causing fluctuations and delayed optimal performance around 9000--10000 epochs.
The right ablation curves reveal unstable training without \CLBULink, even underperforming the baseline.
During early training, uncertain samples disrupt optimization; although approaching our model at 4000 and 8000 epochs, instability persists.
After 10000 epochs, performance gradually declines, indicating a non-convergent training tendency.

Weak signals, noise-dominated bursts, and imbalanced classes induce high uncertainty in teacher predictions and bounding-box regression.
\CLBULink\ suppresses unstable high-response samples by partially excluding them from the main gradient pathway.
This directs optimization toward reliable samples, reducing early error accumulation and improving later convergence smoothness.

\subsubsection{Ablation and Analysis of Multi-dimensional Feature Fusion Weights}
\label{subsubsec6_4_4}

It is the feature fusion weights, GMM prototype numbers, and combined credibility scores that critically determine the detection performance of our model.
Sections~\ref{subsubsec6_4_4} - \ref{subsubsec6_4_8} analyze core and auxiliary parameters using $mAP_{50}$ and recall on an independent validation set.

\begin{table*}[t]
\centering
\caption{Results of the ablation study on feature fusion weights.}
\label{tab4}
\footnotesize
\setlength{\tabcolsep}{10pt}
\renewcommand{\arraystretch}{1.15}
\begin{tabular}{@{}cccc@{}}
\toprule
$\lambda_S$ & $\lambda_H$ & $\lambda_D$ & $mAP_{50}$ \\
\midrule
0.5 & 0.25 & 0.25 & 0.853 \\
0.25 & 0.5 & 0.25 & 0.875 \\
0.25 & 0.25 & 0.5 & 0.858 \\
0.2 & 0.7 & 0.1 & \textbf{0.877} \\
\bottomrule
\end{tabular}
\end{table*}

In Table~\ref{tab4}, we show the impact of feature fusion weights with different ratios on $mAP_{50}$.
We assign each of the three feature types as the dominant component in feature fusion.
Semantic-dominant fusion achieves the lowest $mAP_{50}$ of 0.853, while direction-dominant fusion reaches only 0.858.
HFSD-dominant fusion achieves the highest detection performance, reaching an $mAP_{50}$ of 0.875.

In SRB spectra, background thermal noise often produces high-level semantic activations resembling weak burst events.
Such pseudo-similarity degrades the discriminative capability of semantic-dominant feature representations.
Over-reliance on deep semantic features pretrained on natural images may lead to semantic overfitting.

Fine-grained weight tuning shows that $\lambda_S=0.2$, $\lambda_H=0.7$, and $\lambda_D=0.1$ achieve the optimal $mAP_{50}$ of 0.877.
In solar spectra, burst events represent transient flux enhancements, manifested as concentrated hue and intensity variations.
Therefore, retaining 20\% semantic features and 10\% directional features preserves context and suppresses interference, approaching optimal performance.

\subsubsection{Ablation and Analysis of combined credibility weights}
\label{subsubsec6_4_5}

The number of GMM components directly determines intra-class diversity representation of SRB.
We search $K$ from 3 to 9, reconstruct prototypes, and evaluate detection performance on the validation set.
Table~\ref{tab5} presents the ablation results of different GMM component numbers.

\begin{table*}[t]
\centering
\caption{Results of the ablation study on the number of cluster centers.}
\label{tab5}
\footnotesize
\setlength{\tabcolsep}{9pt}
\renewcommand{\arraystretch}{1.15}
\begin{tabular}{@{}cccccccc@{}}
\toprule
$K$ & 3 & 4 & 5 & 6 & 7 & 8 & 9 \\
\midrule
$mAP_{50}$ & 0.863 & 0.869 & 0.873 & 0.870 & \textbf{0.880} & 0.873 & 0.875 \\
\bottomrule
\end{tabular}
\end{table*}

When K=3, the model's $mAP_{50}$ is at its lowest, reaching only 0.863.
This indicates that \MSPLink\ provides only moderate guidance to the model and that the prototypes lack sufficient discriminative power regarding the boundaries of complex samples.
We gradually increased the number of cluster centers with a step size of 1, and the detection accuracy showed an upward trend.
At K=7, $mAP_{50}$ reaches its maximum of 0.880, and the model achieves its performance peak.
When we attempted to further increase the number of cluster centers, the accuracy declined slightly.
An excessive number of cluster centers led to severe fragmentation of the feature space.
Therefore, we ultimately determined that K=7 is the optimal number of centers for the proposed method.

\subsubsection{Ablation and Analysis of the Number of GMM Prototypes}
\label{subsubsec6_4_6}
The combined credibility score integrates detection confidence, multidimensional structural consistency, and distribution reliability with weights $[\alpha,\beta,1-\alpha-\beta]$.
This subsection performs a grid-based hyperparameter search for $(\alpha,\beta)$.
The search space is constrained to $\alpha,\beta\in[0,1]$ with $\alpha+\beta\leq1$.

The search adopts two stages: coarse grid search with 0.1 steps, followed by fine-grained refinement with 0.05 steps.
During optimization, detector parameters remain frozen, and only the pseudo-label filtering mechanism is activated.

\begin{table*}[t]
\centering
\caption{Results of the ablation study on combined credibility weights.}
\label{tab6}
\footnotesize
\setlength{\tabcolsep}{12pt}
\renewcommand{\arraystretch}{1.15}
\begin{tabular}{@{}ccc@{}}
\toprule
$\alpha$ & $\beta$ & $mAP_{50}$ \\
\midrule
0.6 & 0.2 & 0.837 \\
0.5 & 0.3 & 0.843 \\
0.4 & 0.4 & 0.847 \\
0.3 & 0.5 & 0.861 \\
0.2 & 0.6 & 0.860 \\
0.1 & 0.7 & 0.859 \\
0.2 & 0.7 & 0.865 \\
0.2 & 0.5 & 0.871 \\
0.2 & 0.4 & \textbf{0.879} \\
0.2 & 0.45 & 0.874 \\
0.2 & 0.35 & 0.874 \\
\bottomrule
\end{tabular}
\end{table*}

Table~\ref{tab6} reports detailed grid-search results, where $(\alpha,\beta)=(0.4,0.4)$ achieves an initial $mAP_{50}$ of 0.847.
When teacher confidence dominates with $(\alpha,\beta)=(0.6,0.2)$, $mAP_{50}$ decreases to the lowest value of 0.837.
This indicates overconfident teacher predictions caused by domain discrepancy, leading to biased burst representation learning.
Reducing $\alpha$ and increasing $\beta$ gradually improves performance, validating our hypothesis.
However, excessive structural consistency weighting ($\beta>0.5$) weakens distribution reliability and increases false positives.
At $(\alpha,\beta)=(0.2,0.4)$, structural consistency captures burst patterns, distribution reliability preserves locations, achieving the optimal $mAP_{50}$ of 0.879.
Then we use this value as the initialization point to conduct fine-grained search for improved boundaries.
Fine-grained tuning provides marginal gains, as $(0.2,0.45)$ and $(0.2,0.35)$ both achieve 0.874, only 0.002 below the optimum; therefore, $(0.2,0.4)$ is adopted.

\subsubsection{Ablation study on CLBU module parameters}
\label{subsubsec6_4_7}

In \CLBULink\ module, $\chi$ balances classification and localization uncertainties, $\tau_u$ controls penalty smoothness, and $w_{\min}$ prevents weight collapse.
These parameters regulate uncertainty penalties and training smoothness.
The initial settings are $\chi=0.3$, $\tau_u=1.0$, and $w_{\min}=0.2$.
Each candidate is repeated three times with identical seeds; averaging mitigates stochastic variance, and lower variance is preferred.

\begin{table*}[t]
\centering
\caption{Results of the ablation study on $\chi$ module parameters.}
\label{tab7}
\footnotesize
\setlength{\tabcolsep}{10pt}
\renewcommand{\arraystretch}{1.15}
\begin{tabular}{@{}ccccccc@{}}
\toprule
$\chi$ & 0.1 & 0.2 & 0.3 & 0.5 & 0.7 & 1 \\
\midrule
$mAP_{50}$ & 0.859 & 0.864 & 0.870 & \textbf{0.872} & 0.871 & 0.868 \\
\bottomrule
\end{tabular}
\end{table*}

Table~\ref{tab7} analyzes $\chi$ sensitivity, which balances bounding-box regression variance and classification entropy in uncertainty estimation.
Experimental results show that when $\chi$ is reduced to 0.1, the $mAP_{50}$ is only 0.859.
We gradually adjusting the value, we found that the model achieved its optimal detection performance of 0.872 at $\chi = 0.5$.
This indicates balanced localization and classification uncertainties are essential for pseudo-label quality assessment.
Larger $\chi$ values over-penalize localization uncertainty, discarding reliable samples and degrading accuracy.

\begin{table*}[t]
\centering
\caption{Results of the ablation study on $\tau_u$ module parameters.}
\label{tab8}
\footnotesize
\setlength{\tabcolsep}{12pt}
\renewcommand{\arraystretch}{1.15}
\begin{tabular}{@{}cccccc@{}}
\toprule
$\tau_u$ & 0.25 & 0.5 & 0.75 & 1 & 1.5 \\
\midrule
$mAP_{50}$ & 0.860 & \textbf{0.874} & 0.867 & 0.864 & 0.860 \\
\bottomrule
\end{tabular}
\end{table*}

Table~\ref{tab8} presents the ablation study results for the temperature coefficient $\tau_u$.
When $\tau_u$ is set too high, the distribution becomes excessively flat, causing the model to lose its ability to distinguish between noise and burst events.
Thereby undermining the performance of the \CLBULink\ module.
Conversely, the exponential mapping function becomes overly steep.
In this scenario, even samples with slight uncertainty are assigned excessively low weights, which impairs the model's generalization capability.
The table shows that the model's detection accuracy increases.
As $\tau_u$ decreases, drops at $\tau_u=0.2$,achieves an optimal value of 0.874 at $\tau_u=0.5$ ultimately.

\begin{table*}[t]
\centering
\caption{Results of the ablation study on $w_{\min}$ module parameters.}
\label{tab9}
\footnotesize
\setlength{\tabcolsep}{10pt}
\renewcommand{\arraystretch}{1.15}
\begin{tabular}{@{}cccccccc@{}}
\toprule
$w_{\min}$ & 0 & 0.05 & 0.1 & 0.15 & 0.2 & 0.3 & 0.4 \\
\midrule
$mAP_{50}$ & 0.832 & 0.841 & 0.855 & 0.867 & 0.871 & \textbf{0.876} & 0.870 \\
\bottomrule
\end{tabular}
\end{table*}

Table~\ref{tab9} presents the ablation study results regarding the lower bound of the weight, $w_{min}$.
The dataset of SRB includes weak burst events with low intensity.
However, this does not imply that such samples should be discarded.
In fact, retaining these challenging samples enhances the model's generalization capabilities.
As shown in the table, when $w_{min}=0$, the model completely loses the ability to learn from marginal samples.
This leads to a drop in detection accuracy due to the collapse of training gradients.
As $w_{min}$ increases, we observe that the decline in accuracy, indicating that excessive noise samples were being retained during training. 
Therefore, $w_{min}=0.3$ represents the optimal lower bound for the weight in the proposed method.

\subsubsection{Ablation study on loss function weight parameters}
\label{subsubsec6_4_8}

The total loss function incorporates various regularization terms and consistency constraints.
The hyperparameters $\lambda_a$, $\lambda_p$, and $\lambda_c$ represent the weights for the instance-level alignment loss, prototype contrastive loss, and uncertainty-guided consistency loss.
We set the search space for these hyperparameters to $\{0.05, 0.1, 0.2, 0.5\}$.
In the experiments, we initialized them all to 0.1 to prevent any single loss from overly dominating the direction of gradient descent during training.
This allows us to independently observe the impact of each hyperparameter on model training.

\begin{table*}[t]
\centering
\caption{Results of the ablation study on loss function weight parameters.}
\label{tab10}
\footnotesize
\setlength{\tabcolsep}{12pt}
\renewcommand{\arraystretch}{1.15}
\begin{tabular}{@{}cccc@{}}
\toprule
\multirow{2}{*}{Value} & \multicolumn{3}{c}{$mAP_{50}$} \\
\cmidrule(lr){2-4}
 & $\lambda_a$ & $\lambda_p$ & $\lambda_c$ \\
\midrule
0.05 & 0.841 & 0.849 & \textbf{0.871} \\
0.1 & 0.851 & \textbf{0.863} & 0.865 \\
0.2 & \textbf{0.873} & 0.852 & 0.853 \\
0.5 & 0.857 & 0.840 & 0.847 \\
\bottomrule
\end{tabular}
\end{table*}

Table~\ref{tab10} evaluates individual weight effects by varying one hyperparameter while fixing the others.
For query-level alignment loss weight $\lambda_a$, we increase $\lambda_a$ while fixing $\lambda_p,\lambda_c=0.1$.
Small $\lambda_a$ provides insufficient constraints between online embeddings and offline prototypes, weakening alignment.
However, excessive $\lambda_a$ imposes strong penalties before pseudo-label quality is optimized.
This forces ambiguous queries toward prototypes, resulting in degraded detection performance.
The optimal performance is achieved at $\lambda_a=0.2$, reaching an $mAP_{50}$ of 0.873.

Regarding the weight $\lambda_p$ that controls the prototypical contrastive loss, the prototype alignment mechanism is essentially ineffective when the value is below 0.1.
In this scenario, the model relies primarily on the query-level alignment mechanism for online learning, achieving an accuracy of only 0.849.
When the value exceeds 0.1, the model is overly dominated by multidimensional prototype cluster centers.
Although this suppresses noise to some extent, it diminishes the model's dynamic adaptability during online learning.
This situation can be described as a form of "prototype overfitting".
Therefore, when $\lambda_p=0.1$, the model achieves a local maximum accuracy of 0.863, which is the optimal weight for the prototype contrastive loss.

Regarding the weight $\lambda_c$ that controls the uncertainty-guided consistency loss, the model's detection accuracy gradually declines as the weight value increases.
This indicates that the model benefits from a mild penalty on uncertain predictions.
When the penalty becomes too large, a large number of weak burst events will be oversuppressed. 
At this point, underfitting or convergence stagnation may occur in the later stages of model training.
Therefore, $\lambda_c=0.05$ achieves balanced uncertainty correction, suppressing noise interference while ensuring stable weak-burst feature learning.

\section{Conclusion}
\label{sec7}

Automated SRB detection remains challenging due to complex backgrounds, unstable signals, scarce annotations, and costly manual labeling.
Accordingly, we introduce the first semi-supervised detection framework for SRB that leverages multi-dimensional prototype guidance.
The framework integrates \MSPLink, \SPCLink, and \CLBULink\ modules, achieving robust SRB detection and generalization capability.
Under a low-label regime with only 10\% annotations, our model achieves an $mAP_{50}$ of 87.9\%.
Notably, our model achieves 91.2\% $mAP_{50}$ for highly variable Type III SRB easily confused with background noise.
For the extremely scarce and morphologically diffuse Type IV tail class, our model achieves a 5.0\% mAP gain over the baseline.
Despite weak signals and blurred boundaries, MGSDETR4SRB preserves robust recall performance of 87\%.

Despite significant advances across key metrics, our model still suffers from several non-negligible limitations.
One limitation is that high-dimensional feature extraction and GMM clustering inevitably introduce additional computational and storage overhead.
Fortunately, the entire prototype construction process is offline, imposing no burden on training or downstream tasks.
Moreover, Transformer-based detectors incur high parameter complexity and memory consumption, challenging real-time deployment.

The proposed multidimensional prototype-driven architecture extends beyond solar physics, exhibiting strong transferability across domains.
With limited high-quality domain annotations, our model theoretically enables adaptive feature alignment for arbitrary spectrograms via representative prototype reconstruction.
Future work will explore replacing the Transformer encoder with selective state space models to enable low-latency real-time SRB streaming.
Furthermore, TensorRT-based optimization and mixed-precision quantization will facilitate deployment on edge GPUs or dedicated NPUs.

\begin{authorcontribution}
Methodology, Qiao Cheng and Guowu Yuan; software, Qiao Cheng and Hao Zhou; validation, Qiao Cheng and Hao Wu; writing—original draft preparation, Qiao Cheng and Guowu Yuan; writing—review and editing, Guowu Yuan and Liang Dong; supervision, Guowu Yuan. All authors have read and agreed to the published version of the manuscript.
\end{authorcontribution}

\begin{fundinginformation}
This research was funded by the National Natural Science Foundation of China (Gran No. 12263008), the Key R\&D Program of Yunnan Province (Grant No. 202303AP140003), Yunnan Province Visual and Cultural Innovation Team (Grant No. 202505AS350009), and Joint Special Project Research Foundation of Yunnan Province (Grant No.202401BF070001-023).
\end{fundinginformation}

\begin{ethics}
\begin{conflict}
The authors declare no competing interests.
\end{conflict}
\end{ethics}


\bibliographystyle{spr-mp-sola}
\bibliography{sola_bibliography_example}

\end{document}